\documentclass[letterpaper]{article} 
\usepackage[preprint]{aaai2027} 
\usepackage{xspace}
\usepackage[hyphens]{url}  
\usepackage{graphicx} 
\usepackage{natbib}  
\usepackage{caption} 
\newcommand{\method}{\textsc{GReDI}\xspace}
\usepackage{algorithm}
\usepackage{algorithmic}

\usepackage{newfloat}
\usepackage{listings}
\DeclareCaptionStyle{ruled}{labelfont=normalfont,labelsep=colon,strut=off} 
\floatstyle{ruled}
\newfloat{listing}{tb}{lst}{}
\floatname{listing}{Listing}

\usepackage{booktabs}
\usepackage{tcolorbox}
\usepackage{amsmath}
\usepackage{amssymb}
\usepackage{multirow}
\usepackage{xcolor}
\usepackage{makecell} 
\usepackage{threeparttable}
\usepackage{subcaption}

\title{AAAI Press Anonymous Submission\\Instructions for Authors Using \LaTeX{}}
\author{
    Written by AAAI Press Staff\textsuperscript{\rm 1}\thanks{With help from the AAAI Publications Committee.}\\
    AAAI Style Contributions by Peter Patel Schneider,
    Sunil Issar,\\
    J. Scott Penberthy,
    George Ferguson,
    Hans Guesgen,
    Francisco Cruz\equalcontrib\corresponding,
    Marc Pujol-Gonzalez\equalcontrib\corresponding
}
\affiliations{
    \textsuperscript{\rm 1}Association for the Advancement of Artificial Intelligence\\

    1101 Pennsylvania Ave, NW Suite 300\\
    Washington, DC 20004 USA\\
    proceedings-questions@aaai.org
}

\title{\method: Relational Database Imputation via Conditional Heterogeneous Graph Diffusion}

\author{Yaqi Yang, Ziqi Xu, Yongli Ren, Xin Zheng\corresponding}

\affiliations{
    RMIT University, Melbourne, VIC, Australia\\
    S4219362@student.rmit.edu.au,  ziqi.xu@rmit.edu.au,  yongli.ren@rmit.edu.au, 
    xin.zheng2@rmit.edu.au 
}

\begin{document}

\maketitle

\begin{abstract}
Relational databases (RDBs) have attracted increasing attention for representing structured tabular data through multiple tables connected by primary-foreign key relations. Despite recent advances in predictive learning, \textbf{RDB missing value imputation} remains largely unexplored. Unlike single-table imputation, RDB imputation faces several unique challenges, including \textit{cross-table dependency capture, complex relational topology learning, and the trade-off between distribution alignment and imputation quality}. 
To address these challenges, we propose the first generative and conditional heterogeneous graph learning framework for relational database imputation, namely conditional heterogeneous \underline{\textbf{\textsc{G}}}raph diffusion based \underline{\textbf{\textsc{Re}}}lational \underline{\textbf{\textsc{D}}}atabase \underline{\textbf{\textsc{I}}}mputation, dubbed \textbf{\method}. Specifically, our proposed \method contains three core submodules, including (1) \textit{dynamic observation-aware diffusion}, (2) \textit{intra-table attribute dependency modeling}, and (3) \textit{distribution-imputation representation consistency}, enabling effective and accurate imputation of missing values in RDB. We further introduce a comprehensive evaluation scheme covering four real-world RDB datasets with four missingness ratios, eleven baseline methods, and three evaluation metrics. Across more than 700 experimental cases, \method consistently demonstrates its superior performance for RDB imputation.
\end{abstract}

\section{Introduction}
Relational databases (RDBs) are the predominant form used to represent
complex structured data, underlying diverse real-world systems~\cite{fey2024relationaldl,robinson2024relbench,schlichtkrull2018rgcn}. Unlike a single flat table~\cite{robinson2024relbench}, an RDB typically consists of multiple interlinked tables; entity attributes are normalized and distributed across multiple tables linked by primary-foreign key (PK-FK) relations. This structure underlies a wide range of practical applications, for instance, diagnosis and risk prediction from electronic health records \cite{choi2017gram, johnson2023mimiciv}, fraud detection over financial transaction networks \cite{dou2020caregnn}, and product recommendation in e-commerce \cite{ying2018pinsage}. Given these characteristics, RDBs have attracted growing interest at the intersection of relational data and graph machine learning, where rows of an RDB are transferred as nodes and PK-FK relations as edges. Relational database prediction tasks can be modeled with graph neural networks (GNNs), e.g., RelGNN~\cite{chen2025relgnn} and the Relational Graph Transformer \cite{dwivedi2025relgt}, driving growing interest in relational deep learning as a general paradigm for structured data~\cite{yang2026world,li2026dynamic}.

\begin{figure}[t]
    \centering      \includegraphics[width=\columnwidth]{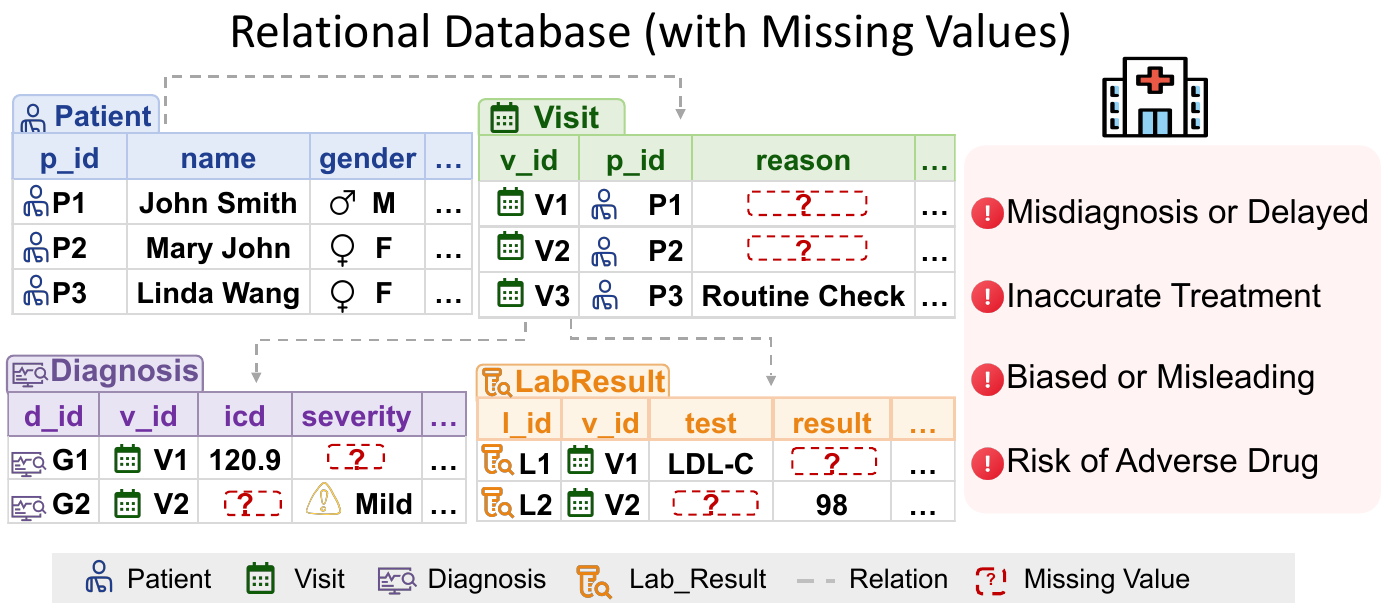}
    \caption{Illustration of missing values in relational databases.}
    \label{fig:motivation}
\end{figure}

Despite promising progress made in existing RDB prediction tasks, one data-centric problem consistently limits RDB learning and analysis: \textbf{missing values}. In practice, RDBs are often incomplete, where missing values could come from missing user input or sensor data collection failures. As shown in Figure~\ref{fig:motivation}, a missing lab-test result in a patient's medical record can prevent an accurate downstream diagnosis, leading to misdiagnosis or delayed and inaccurate treatment. Consequently, incomplete relational data undermines the reliability of any decision-making system built on RDBs, across domains far beyond healthcare.

Unlike imputation on a single flat table, e.g., MissForest~\cite{stekhoven2012missforest}, 
ReMasker~\cite{du2024remasker}, TabCSDI~\cite{zheng2022diffusion}, which recover missing values from within-table signal, RDB imputation faces a unique obstacle:
\begin{tcolorbox}
[boxsep=0mm,left=1.2mm,right=1.2mm,colframe=black!55,colback=black!0]
{\small{\textit{The information relevant to a missing value is often not within that table itself, but scattered across rows in other tables, connected only through primary-foreign key (PK-FK) relationships.}}}
\end{tcolorbox}
This leads to three core challenges for RDB missing value imputations. For the first challenge, \textbf{C1: Cross-table dependency capture}, a missing value in one table may be strongly associated with attributes stored in other tables. Applying single-table imputation methods by straightforwardly joining them into one flat table cannot effectively model these cross-table dependencies, resulting in suboptimal imputation performance and high computational costs.
For the second challenge,
\textbf{C2: Complex relational topology learning}, where real-world RDB schemas often exhibit complex relational structures. A table may have multiple foreign keys, or multi-hop dependency chains. Effectively modeling such complex relational topologies for RDB imputation remains an open problem.
For the third challenge, \textbf{C3: Trade-off between distribution alignment vs. imputation quality}, where few recent diffusion-based methods, such as ClavaDDPM~\cite{pang2024clavaddpm} and GRDM~\cite{ketata2025grdm}, are designed to learn the overall data distribution for synthetic tabular data generation. Their objective is to improve the global realism of the generated database rather than the accuracy of recovering individual missing values. Consequently, a generated value may be consistent with the underlying data distribution while still deviating substantially from the true value, making these methods unsuitable for direct application to missing value imputation.

To address these challenges, we first propose a conditional heterogeneous \underline{\textbf{\textsc{G}}}raph diffusion based \underline{\textbf{\textsc{Re}}}lational \underline{\textbf{\textsc{D}}}atabase \underline{\textbf{\textsc{I}}}mputation, dubbed as \textbf{\method}, which captures cross-table dependency and complex relational topology through generative heterogeneous graph learning while balancing the cross-table data distribution and missing value imputation quality through conditional diffusion modeling, leading to more accurate imputation performance across real-world relational databases.
Specifically, our proposed \method contains three modules: (1) \textit{\textbf{Dynamic observation-aware diffusion}}, which first converts the RDB into a heterogeneous graph to preserve cross-table dependency and then dynamically partitions the attributes of each node in the heterogeneous graph into observed conditions and diffusion targets at every training step. As a result, \method learns to condition on arbitrary observed subsets to recover arbitrary missing target subsets, allowing it to handle diverse missing value patterns.
(2) \textit{\textbf{Intra-table attribute dependency modeling}}, which is effectively modeled by a multi-head attention layer, capturing input-dependent inter-attribute interactions, therefore allowing the model to selectively attend to the most relevant observed attributes.
and (3) \textit{\textbf{Distribution-imputation representation consistency}}, constrains the representation of each row to stay predictive of
the representation of its raw view, through a mutual information maximization consistency regularization, remaining informative under heavy missingness.

In this paper, our contributions are as follows:
\begin{itemize}
\item \textbf{New problem.} To the best of our knowledge, we are the first to formalize the RDB imputation as a \textit{\textbf{generative and conditional heterogeneous graph learning}} problem, and build a pipeline that establishes RDB imputation as a tractable research direction.
\item \textbf{New evaluation scheme.} Building on four real-world relational databases from RelBench,
we construct an evaluation scheme for RDB imputation (\textbf{IM-f1}, \textbf{IM-mimic}, 
\textbf{IM-salt}, and \textbf{IM-ratebeer}) comprising 16 settings across four datasets and four missing ratios, plus two entity-driven missing scenario settings.
\item \textbf{New framework.} We first propose 
\textbf{\method}, a graph diffusion-based relational database imputation framework, which contains three modules: \textit{(1) Dynamic observation-aware diffusion, (2) Intra-table attribute dependency modeling, and (3) Distribution-imputation representation consistency}.
\item \textbf{Extensive experiments.} We conduct extensive experiments across these datasets and missingness scenarios, comparing \method against statistical, deep-based, and diffusion-based baselines.
\end{itemize}

\paragraph{Prior Work.}
Our work is highly relevant to (a) \textit{single table tabular imputation}. Imputation methods for tabular and relational data span a wide methodological spectrum, from classical statistical techniques to modern deep models such as MissForest~\cite{stekhoven2012missforest}, ReMasker~\cite{du2024remasker}, and TabCSDI~\cite{zheng2022diffusion}. More recently, LLM-based imputers have leveraged pretrained language models to fill in missing values from tabular context~\cite{wangLLMenhancedMixedtypeData2025,heLLMForestEnsembleLearning2025} (b) \textit{RDB distribution generation.} ClavaDDPM~\cite{pang2024clavaddpm} and GRDM~\cite{ketata2025grdm} extend diffusion to relational databases, but synthesize an entire database rather than recover specific missing entries. A full discussion of related work is provided in Appendix~\ref{sec:appendix-Relatedwork}.


\begin{figure*}[t]
    \centering
    \includegraphics[width=\textwidth]{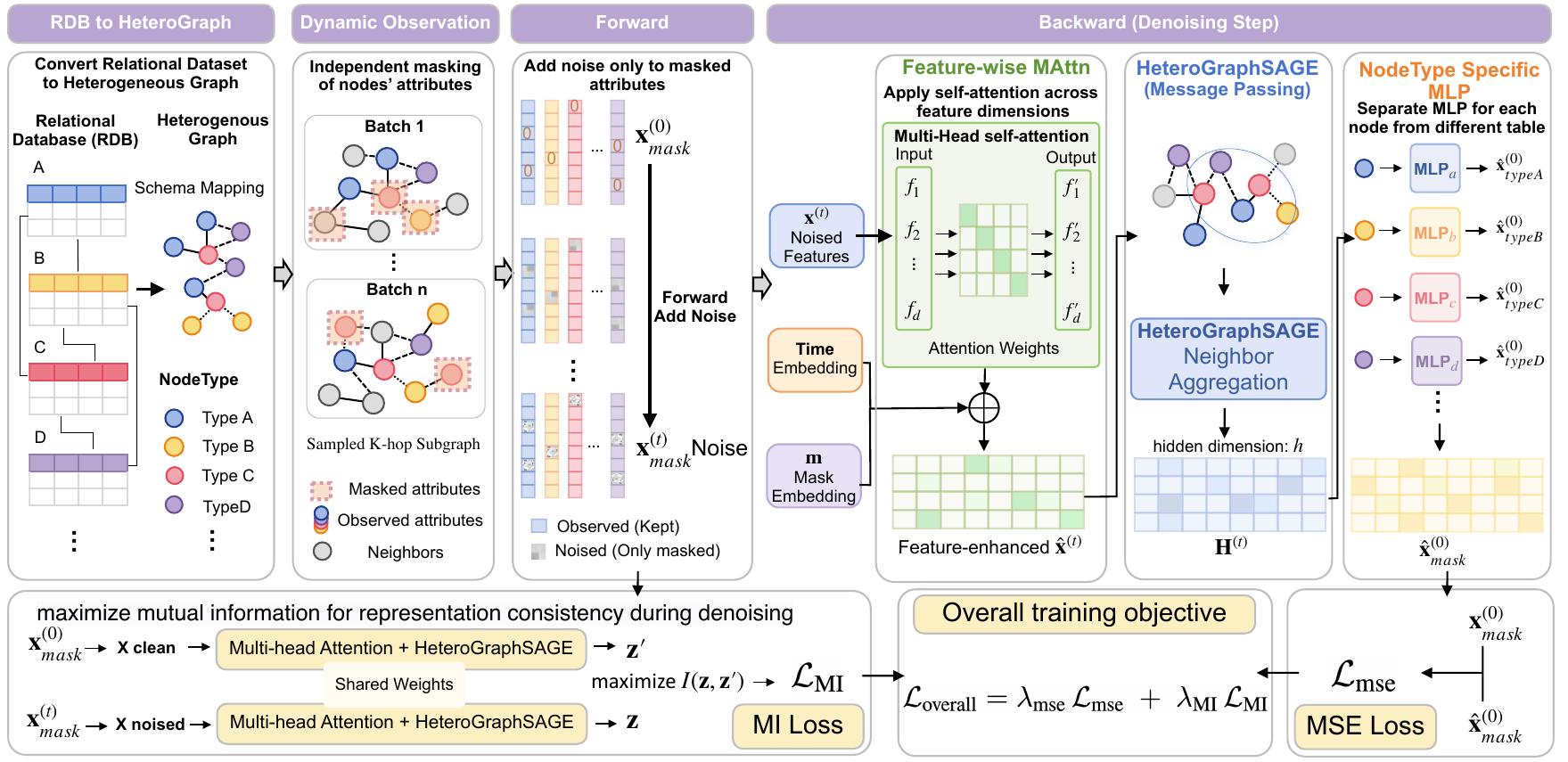}
    \caption{Overview of \method. An RDB is converted into a heterogeneous graph. Dynamic missingness and diffusion noise apply to non-dimensional node attributes, while observable nodes stay observable for relational message passing in each mini-batch. Reverse denoising combines feature-wise MAttn, HeteroGNN, and node-type-specific MLPs, with an MI consistency objective.}
    \label{fig:framework}
\end{figure*}

\section{Methodology}

We propose \method, a graph diffusion based relational database imputation method that represents an RDB as a heterogeneous graph and recovers missing values through denoising conditioned on observed entries and relational structure. An overview of the proposed framework is shown in Figure~\ref{fig:framework}. 
See Appendix~\ref{sec:background} for more background details.

\subsection{Problem Formulation}
\label{sec:problem}

\paragraph{RDB Imputation as Conditional Graph Generation.}We represent the RDB as the heterogeneous graph $\mathcal{G} = (V, E, \mathcal{X})$, following the typically Relbench~\cite{robinson2024relbench}. During training, each batch is constructed from a set of seed nodes \(S\) and their neighbors. Every node $v \in V$ has attributes 
$\mathbf{x}_v \in \mathbb{R}^{d_v}$ 
and a dynamic binary observation mask 
$\mathbf{m}_v \in \{0,1\}^{d_v}$ 
(Appendix~\ref{sec:background}): $\mathbf{m}_v[j]=1$ marks the $j$-th attribute of row $r(v)$ as missing, and 
$\mathbf{x}_v^{\text{obs}} = (\mathbf{1} - \mathbf{m}_v) \odot \mathbf{x}_v$ 
is the observed part of $\mathbf{x}_v$. Given the graph structure $(V,E)$, the observed attributes 
$\mathcal{X}^{\text{obs}} = \{\mathbf{x}_v^{\text{obs}}\}_{v \in V}$, 
and the dynamic missing $\mathcal{M} = \{\mathbf{m}_v\}_{v \in V}$, our goal is to model
\begin{equation}
  p\big(\mathcal{X} \mid V, E, \mathcal{X}^{\text{obs}}, \mathcal{M}\big).
  \label{eq:target}
\end{equation}
We model this distribution with a diffusion model defined over the graph (Appendix~\ref{sec:background}). Observed entries must remain trustworthy, so the forward process corrupts only the entries to be recovered, keeps $\mathbf{x}_v^{\text{obs}}$ observable, and trains the network to reconstruct missing entries from the observed ones rather than jointly with them. Dimension tables (Appendix~\ref{sec:background}) are kept fixed at $t=0$; they serve only as conditioning context.

\subsection{Dynamic Observation-Aware Diffusion Model}
\label{sec:mask-diffusion}

\paragraph{Forward Process.} At every training step, we sample a $K$-hop training subgraph via disjoint neighborhood sampling, consisting of a set of seed nodes $\mathcal{S}$ and their neighbors, together with a timestep $t \sim \mathcal{U}\{1,\dots, T\}$ shared by every node in the subgraph, so timesteps are consistent across the subgraph.  For every node $v$ from a non-dimensional table, we independently sample a mask
\begin{equation}
  \mathbf{m}_v \sim \mathrm{Bernoulli}(\rho)^{d_v},
  \label{eq:mask-sample}
\end{equation}
where $\rho$ is a mask ratio hyperparameter. This dynamic missingness reflects that, in real RDBs, missingness is not confined to a single target row but is scattered across PK-FK-linked rows (Figure~\ref{fig:motivation}); training under this regime prevents the denoiser from implicitly assuming its relational context is always fully observed. Only masked entries are gradually noised: given the original value $\mathbf{x}_v^{(0)}$, we can compute its noise distribution at any timestep $t$ directly, without simulating every step,
\begin{equation}
  q\big(\mathbf{x}_v^{(t)} \mid \mathbf{x}_v^{(0)}\big) = \mathcal{N}\big(\mathbf{x}_v^{(t)}; \sqrt{\bar\alpha_t}\,
  \mathbf{x}_v^{(0)}, (1-\bar\alpha_t)\mathbf{I}\big),
  \label{eq:ddpm-closedform}
\end{equation}
with $\bar\alpha_t = \prod_{i=1}^{t}(1-\beta_i)$ for a fixed variance schedule $\beta_1,\ldots,\beta_T$ (see Appendix~\ref{sec:background} for the derivation); observed entries pass through unchanged at every timestep:
\begin{align}
  \tilde{\mathbf{x}}_v^{(t)} = {}& (\mathbf{1} - \mathbf{m}_v) \odot \mathbf{x}_v^{(0)} \notag \\
  &+ \mathbf{m}_v \odot \Big(\sqrt{\bar\alpha_t}\, \mathbf{x}_v^{(0)} + \sqrt{1-\bar\alpha_t}\, \boldsymbol{\varepsilon}_v\Big),
  \label{eq:mask-forward}
\end{align}
with $\boldsymbol{\varepsilon}_v \sim \mathcal{N}(0, \mathbf{I})$.
Equation~\eqref{eq:mask-forward} reduces to standard, node-wise Gaussian diffusion when $\mathbf{m}_v = \mathbf{1}$, and to a mask-conditioned, noise-free auto-encoding corruption when $\mathbf{m}_v = \mathbf{0}$; both regimes are covered by a single rule. As an ablation, masked entries can instead be deterministically zeroed regardless of $t$, $\tilde{\mathbf{x}}_v^{(t)} = (\mathbf{1}-\mathbf{m}_v)\odot \mathbf{x}_v^{(0)}$, which gives an auto-encoding style corruption rather than a diffusion one; we compare both variants experimentally in Section~\ref{sec:experiment}.

\paragraph{Reverse Process.} The denoiser takes the $K$-hop neighborhood subgraph of $v$, written $\tilde{\mathcal{G}}_{v}^{(t)}$, the masks of every node, and the shared timestep $t$, and directly predicts the target attributes,
\begin{equation}
  \hat{\mathbf{x}}_v^{(0)} = f_\theta\big(\tilde{\mathcal{G}}_{v}^{(t)}, \mathcal{M}_{v}, t\big),
  \qquad v \in \mathcal{S}.
  \label{eq:x0-pred}
\end{equation}
We use this parametrization $\mathbf{x}_0$ instead of predicting the injected noise $\mathbf{\varepsilon}$; the imputation calls for a single point estimate of the missing entries, not a diverse set of completions, and direct regression onto $\mathbf{x}_v^{(0)}$ gives a more direct training signal. Substituting $\hat{\mathbf{x}}_v^{(0)}$ into the standard DDPM posterior mean, denoted $\tilde{\mu}_t(\cdot,\cdot)$, 
gives one reverse step,
\begin{equation}
  \tilde{\mu}_t\big(\tilde{\mathbf{x}}_v^{(t)}, \hat{\mathbf{x}}_v^{(0)}\big) =
  \frac{\sqrt{\bar\alpha}_{t-1}\,\beta_t}{1-\bar\alpha_t}\, \hat{\mathbf{x}}_v^{(0)} \;+\;
  \frac{\sqrt{\alpha_t}\,(1-\bar\alpha_{t-1})}{1-\bar\alpha_t}\, \tilde{\mathbf{x}}_v^{(t)}.
  \label{eq:posterior-mean}
\end{equation} 

\subsection{Denoising Network Architecture}
\label{sec:arch}

We parametrize $f_\theta$ with a heterogeneous message-passing GNN (see Appendix~\ref{sec:background}), instantiated as heterogeneous GraphSAGE, that jointly processes all nodes in $\tilde{\mathcal{G}}_{v}^{(t)}$. Each node's input embedding combines three components: (1) a feature self-attention module that models dependencies between attributes of the same row, (2) an encoding of which attributes are missing, and (3) an encoding of the current diffusion timestep.

\paragraph{Intra-table Attribute Dependency Modeling.} 
We treat every scalar attribute as a token. Each entry $\tilde{\mathbf{x}}_v^{(t)}[j]$ is embedded by a shared linear map $\phi: \mathbb{R} \to \mathbb{R}^{f}$, and the resulting $d_v$ tokens are passed through a multi-head self-attention layer (see Appendix~\ref{sec:background}) so that attributes of the same row can attend to one another,
\begin{align}
  T_v &= \mathrm{MAttn}\big(\phi(\tilde{\mathbf{x}}_v^{(t)})\big), \\
  \mathbf{h}_v^{\text{feat}} &= \psi\Big(\mathrm{flatten}\big(\mathrm{LN}(\phi(\tilde{\mathbf{x}}_v^{(t)}) +
  T_v)\big)\Big),
  \label{eq:feat-attn}
\end{align}
where $\mathrm{LN}$ is layer normalization and $\psi: \mathbb{R}^{d_v f} \to \mathbb{R}^{d_t}$ projects the flattened tokens to the model dimension $d_t$. A single dense projection of the whole attribute vector only captures such intra-table (inter-column) dependencies implicitly; this token-level attention makes them explicit.

\paragraph{Dynamic Missingness Representation.} Knowing which entries are missing is informative on its own, independent of their corrupted values, so we embed the mask linearly and add it to the node's initial representation together with a sinusoidal timestep embedding $\mathrm{Time}(t)$:
\begin{equation}
  \mathbf{h}_v = \mathbf{h}_v^{\text{feat}} + \mathrm{\mathbf{Time}}(t) + W_m \mathbf{m}_v.
  \label{eq:mask-embed}
\end{equation}
The embeddings $\{\mathbf{h}_v\}$ of every node in $\tilde{\mathcal{G}}_{v}^{(t)}$ are propagated through $K$ layers of heterogeneous message passing (see Appendix~\ref{sec:background}) to give node representations $\{\mathbf{h}_v\}$. A node type specific MLP head then decodes $\hat{\mathbf{x}}_v^{(0)} = \mathrm{MLP}^{(i)}(\mathbf{h}_v)$ for a node $v$ of type $i$.

\subsection{Training Objective}
\label{sec:objective}

\paragraph{Dynamic Reconstruction Loss.} We train $f_\theta$ to reconstruct only the masked seed entries, ensuring that already-observed entries and neighbors do not dominate the loss:
\begin{equation}
  \mathcal{L}_{\text{mse}}(\theta) = \mathbb{E}_{v,t,\mathcal{M}}
  \left[ \frac{1}{|\mathcal{S}|}
\sum_{v\in\mathcal{S}} \frac{\big\| \mathbf{m}_v \odot \big(\mathbf{x}_v^{(0)} - \hat{\mathbf{x}}_v^{(0)}\big) \big\|_2^2}
  {\|\mathbf{m}_v\|_1 + \epsilon}\right],
  \label{eq:rec-loss}
\end{equation}
where the expectation is taken over nodes $v$ sampled uniformly at random with their $K$-hop training subgraph, over $t \sim \mathcal{U}\{1,\ldots, T\}$, and over the mask drawn as in Eq.~\eqref{eq:mask-sample}; $\epsilon$ avoids division by zero when a node has no masked entries in a given batch.

\paragraph{Distribution-Imputation Representation Consistency.} 
The denoiser has to build informative representations from input that is arbitrarily corrupted and only partially observed. We encourage the corrupted-view representation to remain predictive of the corresponding clean-view representation, with an entry-wise loss. Let $\mathbf{z}_v = \mathbf{h}_v$ be the embedding from the corrupted view $\tilde{\mathcal{G}}_{v}^{(t)}$ (Eq.~\eqref{eq:mask-embed}), 
and let $\mathbf{z}_v' = \mathbf{h}_v'$ be the embedding from the same HeteroGNN run on the clean view (every node with $\mathbf{m}_{v'} = \mathbf{0}$ and $t = 0$), with gradients not backpropagated through this clean-view branch.
We align the two views with a contrastive cross-entropy objective \cite{oord2018cpc}: for a batch $B$ of nodes of the same type, we compute all pairwise similarities between $\{\mathbf{z}_v\}_{v \in B}$ and $\{\mathbf{z}_v'\}_{v \in B}$, and train the model to identify, for each $v$, its own $z_v'$ among the $|B|-1$ others, which serve as negatives:
\begin{equation}
  \mathcal{L}_{\text{MI}}(\theta) = -\frac{1}{|B|} \sum_{v \in B} \log
  \frac{\exp\big(\mathrm{sim}(\mathbf{z}_v, \mathbf{z}_v') / \tau\big)}
  {\sum_{v' \in B} \exp\big(\mathrm{sim}(\mathbf{z}_v, \mathbf{z}_{v'}') / \tau\big)},
  \label{eq:mi-loss}
\end{equation}
with $\mathrm{sim}(\cdot,\cdot)$ the cosine similarity. 

The overall training objective is
\begin{equation}
  \mathcal{L}_{\text{overall}}(\theta) = {\lambda}_{\text{mse}}\, \mathcal{L}_{\text{mse}}(\theta) \;+\;
  {\lambda}_{\text{MI}}\, \mathcal{L}_{\text{MI}}(\theta).
  \label{eq:total-loss}
\end{equation}

 We optimize with AdamW and maintain an exponential moving average (EMA) of the weights, using the EMA model at inference time \cite{ho2020ddpm}.

\subsection{Test-Time Imputation}
\label{sec:sampling}

When we impute the missing entries at test time, 
we keep observed entries $\mathbf{x}_v^{\text{obs}}$ as:
\begin{equation}
  \mathbf{x}_v^{(T)} = (\mathbf{1} - \mathbf{m}_v) \odot \mathbf{x}_v^{\text{obs}} + \mathbf{m}_v \odot
  \boldsymbol{\varepsilon}_v, \qquad \boldsymbol{\varepsilon}_v \sim \mathcal{N}(0, \mathbf{I}),
\end{equation}
then, for $t=T,\ldots,1$, denoise all nodes in the graph jointly in parallel (batching $K$-hop neighborhoods using a non-disjoint neighbor sampler at test time) using Eqs.~\eqref{eq:x0-pred}--\eqref{eq:posterior-mean}, and after every reverse step re-insert the observed values,
\begin{equation}
  \mathbf{x}_v^{(t-1)} \leftarrow (\mathbf{1} - \mathbf{m}_v) \odot \mathbf{x}_v^{\text{obs}} + \mathbf{m}_v
  \odot \tilde{\boldsymbol{\mu}}_t\big(\mathbf{x}_v^{(t)}, \hat{\mathbf{x}}_v^{(0)}\big).
  \label{eq:repaint-step}
\end{equation}
Because the forward process never corrupts $\mathbf{x}_v^{\text{obs}}$ (Eq.~(4)), training and sampling agree exactly on the observed-entry distribution, so the ground-truth value is substituted directly at every step. Each step uses the mean-only update of Eq.~(6), without adding posterior noise $\sigma_t z$, for the same reason as the $x_0$-parametrization in Section~\ref{sec:mask-diffusion}. The final $\mathbf{x}_v^{(0)}$ at masked coordinates is returned as the imputed value. As in training, all nodes are denoised in parallel at every timestep, so sampling time scales with the number of reverse-diffusion steps $T$, not with the number of tables in the RDB.

\begin{table}[t]
\centering
\small
\setlength{\tabcolsep}{2.5pt}
\renewcommand{\arraystretch}{0.9}
\begin{tabular}{lccccc}
\toprule
\multirow{2}{*}{Dataset} & \multirow{2}{*}{Raw} & \multicolumn{2}{c}{Cleaned} & \multicolumn{2}{c}{Split} \\
\cmidrule(lr){3-4} \cmidrule(lr){5-6}
&   & Rows & Tables & Train & Test  \\
\midrule
IM-ratebeer & 16,874,623 & 1,890,234 & 13 & 1,470,446 & 636,126 \\
IM-salt     & 4,748,942  & 2,717,752  & 4  & 2,268,890  & 448,862  \\
IM-mimic    & 2,852,339  & 2,852,339  & 6  & 2,283,585  & 572,849  \\
IM-f1       & 97,606     & 97,350     & 9  & 78,021     & 20,471  \\
\bottomrule
\end{tabular}
\caption{Dataset statistics before/after cleaning and train/test split. Dimension tables are duplicated into both train/test datasets; see Appendix~\ref{sec:appendix-Experiment} for details.}
\label{tab:dataset-stats}
\end{table}

\begin{figure}[!t]
    \centering
    \includegraphics[width=\columnwidth]{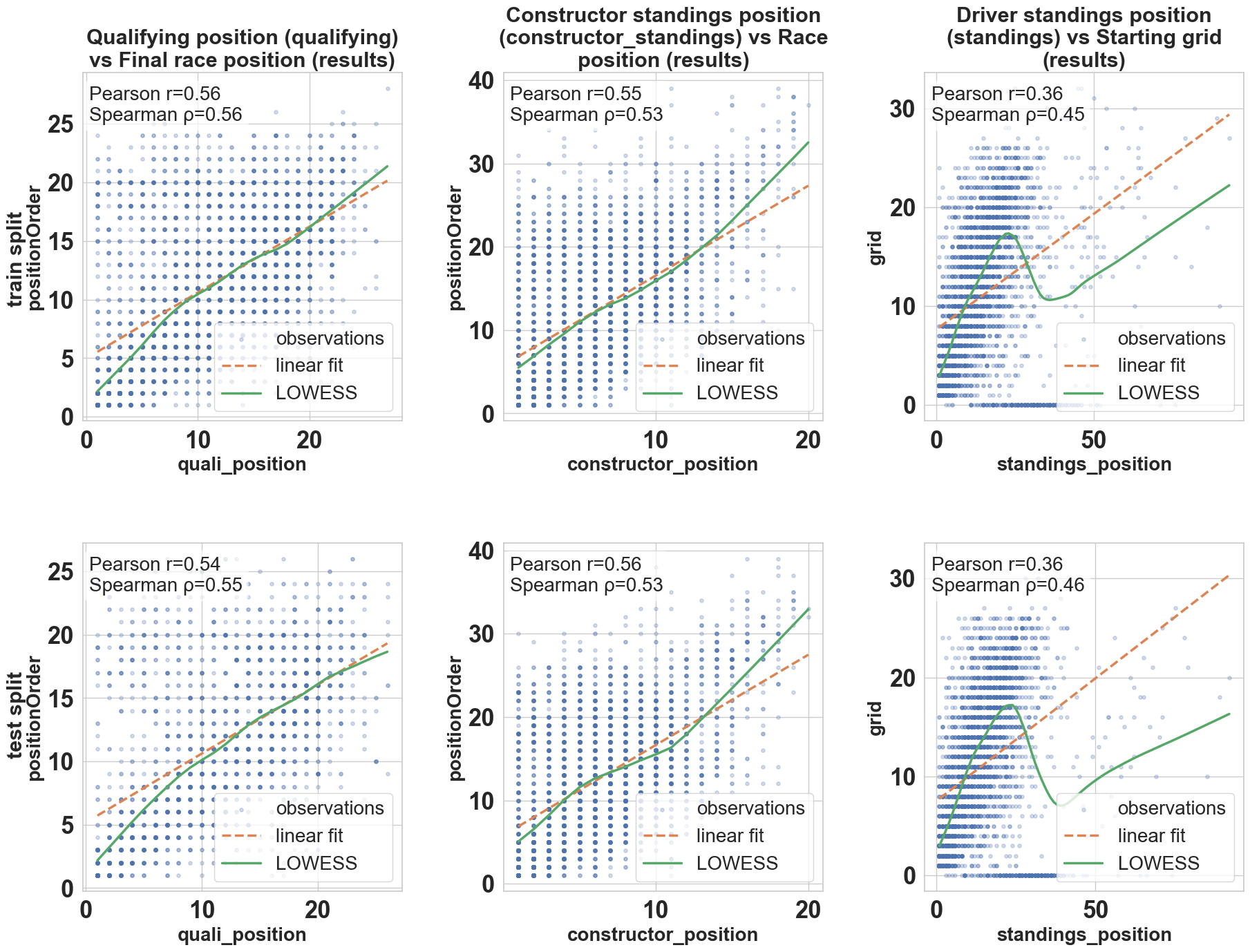}
    \caption{Key cross-table relationships in the IM-f1 database, compared across the train and test splits.}
    \label{fig:f1_split}
\end{figure}

\begin{figure}[!t]
    \centering
    \includegraphics[width=\linewidth]{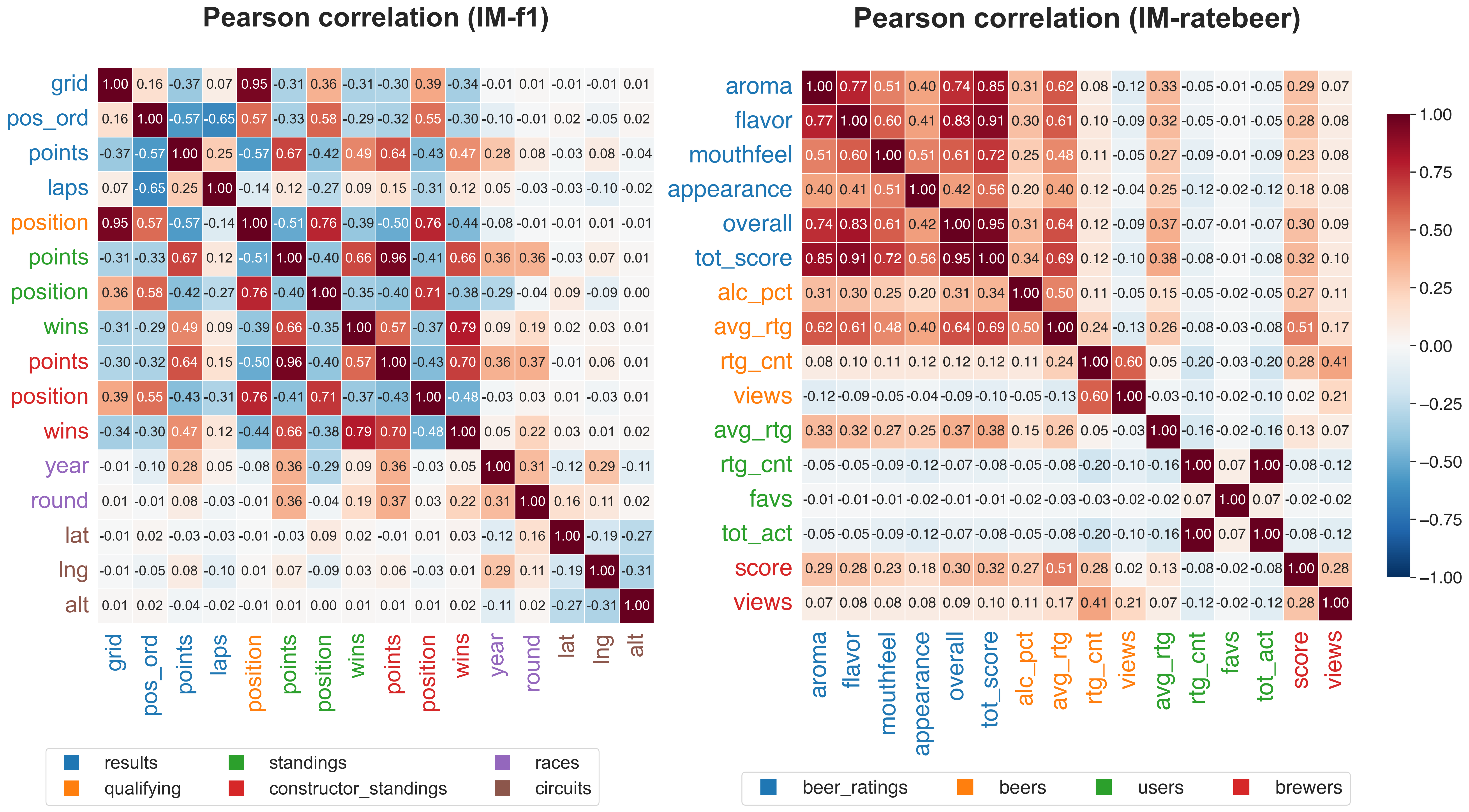}
    \caption{Pearson cross-table correlation heatmaps for IM-f1 and IM-ratebeer. IM-f1 shows stronger correlation.}
    \label{fig:combined}
\end{figure}

\section{Experiments}
\label{sec:experiment}

\subsection{Experiment Setup}

\paragraph{Datasets.}

We construct four RDB imputation datasets from real-world relational databases in RelBench~\cite{robinson2024relbench}: \textbf{rel-f1} and \textbf{rel-ratebeer} from the original release, and \textbf{rel-mimic}/\textbf{rel-salt} from RelBench v2, chosen to span diverse schema sizes (4--13 tables) and domains (sports, consumer reviews, healthcare, enterprise data). Each database is preprocessed and split 80/20 by entity via a central table, propagated through foreign keys, yielding \textbf{IM-f1}, \textbf{IM-ratebeer}, \textbf{IM-salt}, and \textbf{IM-mimic} (statistics in Table~\ref{tab:dataset-stats}; details in Appendix~\ref{sec:appendix-Experiment}). Figure~\ref{fig:f1_split} confirms key cross-table relationships in IM-f1 remain consistent across splits, with analogous checks for the other datasets in Appendix~\ref{sec:appendix-Analysis}. We evaluate imputation under a random missing scenario at four ratios (3\%, 10\%, 30\%, 50\%) on non-key columns of fact tables.


\paragraph{Baselines.}

\label{sec:baselines}

We compare \method against eleven imputation baselines grouped into four families: (1) \textit{Statistical imputers} (Mean, Median); (2) \textit{Classical single-table imputers} (MICE~\cite{vanbuuren2011mice}, MissForest~\cite{stekhoven2012missforest}, KNN~\cite{pujianto2019k}, SVD and SoftImpute~\cite{mazumder2010softimpute}); (3) \textit{Deep single-table imputers}(GAIN~\cite{yoon2018gain}, MIRACLE~\cite{kyono2021miracle}, ReMasker~\cite{du2024remasker}); (4) \textit{diffusion-based single-table imputer}, TabCSDI~\cite{zheng2022diffusion}; and two diffusion-based relational database generators, ClavaDDPM~\cite{pang2024clavaddpm} and GRDM~\cite{ketata2025grdm}. As these generators target unconditional database synthesis, we report them separately as a reference comparison.


\paragraph{Metrics \& Implementation.} 
We evaluate imputation quality with three standard metrics, computed only over the entries masked, in the same normalized space: mean absolute error (MAE), mean squared error (MSE), and root mean squared error (RMSE). All methods share the same split, fixed test missingness, and train-fitted normalization; full baseline and preprocessing protocols are in Appendix~\ref{sec:appendix-baselines}. Full hyperparameter settings for \method (learning rate, batch size, hidden dimension, number of diffusion steps, etc.) are listed in Appendix~\ref{sec:Training-and-Sampling} and the supplementary code.




\begin{table*}[!t]
\centering
\small
\setlength{\tabcolsep}{2.25pt}
\renewcommand{\arraystretch}{0.88}

\begin{threeparttable}
\begin{tabular}{lll|cc|ccccc|c@{\hspace{2pt}}c@{\hspace{2pt}}c|c|c}
\toprule
& & & \multicolumn{2}{c|}{Statistical} & \multicolumn{5}{c|}{Classical Single-table} & \multicolumn{3}{c|}{Deep Single-table} & \multicolumn{1}{c|}{Diffusion} &\multicolumn{1}{c}{Our}  \\
\cmidrule(lr){4-5} \cmidrule(lr){6-10} \cmidrule(lr){11-13} \cmidrule(lr){14-14}
 & Ratio & Metric & Mean & Median & MICE\tnote{a} & MissForest\tnote{b} & KNN\tnote{c} & SVD\tnote{d} & SoftImp\tnote{d} & GAIN\tnote{e} & MIRACLE\tnote{f} & ReMasker\tnote{g} & TabCSDI\tnote{h} & \textbf{\method} \\
\midrule

\multirow{12}{*}{\rotatebox{90}{IM-f1}}
& \multirow{3}{*}{3\%} & MAE & 1.6310 & 1.4459 & 1.6326 & 0.7648 & 0.9233 & 1.5036 & 1.8461 & 1.4324 & 0.9181 & 1.0596 & 0.7961 & \textbf{0.4020$\pm$0.0028} \\
&                       & MSE & 4.6372 & 6.2295 & 4.6079 & 1.8700 & 2.5589 & 4.1404 & 6.5281 & 3.4589 & 2.0553 & 3.1837 & 2.6646 & \textbf{1.2253$\pm$0.0259} \\
&                       & RMSE & 2.1534 & 2.4959 & 2.1466 & 1.3675 & 1.5996 & 2.0348 & 2.5550 & 1.8598 & 1.4336 & 1.7843 & 1.6324 & \textbf{1.1069$\pm$0.0117} \\
\cmidrule(lr){3-15}
& \multirow{3}{*}{10\%} & MAE & 1.6065 & 1.3522 & 1.6464 & 0.7673 & 0.9346 & 1.4716 & 1.8578 & 1.3543 & 0.9222 & 1.0185 & 0.8261 & \textbf{0.4381$\pm$0.0131} \\
&                       & MSE & 4.4546 & 5.6278 & 4.7453 & 1.8430 & 2.5180 & 3.9515 & 6.6551 & 3.2973 & 2.0225 & 2.9315 & 2.7241 & \textbf{1.3566$\pm$0.0738} \\
&                       & RMSE & 2.1106 & 2.3723 & 2.1784 & 1.3576 & 1.5868 & 1.9878 & 2.5798 & 1.8158 & 1.4221 & 1.7122 & 1.6505 & \textbf{1.1644$\pm$0.0318} \\
\cmidrule(lr){3-15}
& \multirow{3}{*}{30\%} & MAE & 1.6269 & 1.4041 & 1.7413 & 0.9175 & 1.0127 & 1.5300 & 1.9276 & 1.5437 & 1.0559 & 1.0761 & 0.9034 & \textbf{0.5221$\pm$0.0139} \\
&                       & MSE & 4.6021 & 5.9782 & 5.3614 & 2.7074 & 2.8690 & 4.2807 & 7.1337 & 3.9293 & 2.5621 & 3.0647 & 3.1864 & \textbf{1.7969$\pm$0.0676} \\
&                       & RMSE & 2.1452 & 2.4450 & 2.3155 & 1.6454 & 1.6938 & 2.0690 & 2.6709 & 1.9822 & 1.6007 & 1.7506 & 1.7850 & \textbf{1.3403$\pm$0.0251} \\
\cmidrule(lr){3-15}
& \multirow{3}{*}{50\%} & MAE & 1.6194 & 1.3873 & 1.8680 & 1.0638 & 1.1604 & 1.5472 & 1.9640 & 1.6210 & 1.2218 & 1.2310 & 1.0014 & \textbf{0.6110$\pm$0.0081} \\
&                       & MSE & 4.5664 & 5.8917 & 6.2179 & 3.5645 & 3.4344 & 4.3357 & 7.4619 & 4.4232 & 3.1174 & 3.6946 & 3.6707 & \textbf{2.2011$\pm$0.0357} \\
&                       & RMSE & 2.1369 & 2.4273 & 2.4936 & 1.8880 & 1.8532 & 2.0822 & 2.7317 & 2.1031 & 1.7656 & 1.9221 & 1.9159 & \textbf{1.4836$\pm$0.0120} \\
\midrule

\multirow{12}{*}{\rotatebox{90}{IM-ratebeer}}
& \multirow{3}{*}{3\%} & MAE & 1.0109 & 0.8867 & 1.1845 & 0.5301 & 0.6152 & 0.8537 & 0.8784 & 1.0805 & 0.4729 & 0.6193 & 0.9637 & \textbf{0.3561$\pm$0.0055} \\
&                       & MSE & 2.9527 & 3.8002 & 5.0822 & 2.1326 & 2.5676 & 2.6331 & 2.7984 & 4.0137 & \textbf{1.6356} & 2.2720 & 19.6253 & 2.0227$\pm$0.0419 \\
&                       & RMSE & 1.7184 & 1.9494 & 2.2544 & 1.4604 & 1.6024 & 1.6227 & 1.6728 & 2.0034 & \textbf{1.2789} & 1.5073 & 4.4300 & 1.4222$\pm$0.0147 \\
\cmidrule(lr){3-15}
& \multirow{3}{*}{10\%} & MAE & 1.0104 & 0.8867 & 1.2111 & 0.6732 & 0.6751 & 0.8637 & 0.8779 & 0.7653 & 0.5822 & 0.6317 & 0.9066 & \textbf{0.3964$\pm$0.0038} \\
&                       & MSE & 2.9406 & 3.7809 & 5.2361 & 2.5388 & 2.6721 & 2.6883 & 2.7775 & 2.5662 & \textbf{1.9380} & 2.2763 & 3.9940 & 2.1217$\pm$0.0332 \\
&                       & RMSE & 1.7148 & 1.9445 & 2.2883 & 1.5934 & 1.6347 & 1.6396 & 1.6666 & 1.6019 & \textbf{1.3921} & 1.5088 & 1.9985 & 1.4566$\pm$0.0114 \\
\cmidrule(lr){3-15}
& \multirow{3}{*}{30\%} & MAE & 1.0106 & 0.8874 & 1.2988 & 0.9252 & 0.7739 & 0.8878 & 0.8878 & 1.0651 & 0.7035 & 0.6732 & 0.7653 & \textbf{0.4796$\pm$0.0032} \\
&                       & MSE & 2.9510 & 3.8000 & 5.9410 & 3.2822 & 2.8157 & 2.7666 & 2.8048 & 3.6786 & \textbf{2.2802} & 2.3164 & 102.4179 & 2.3261$\pm$0.0289 \\
&                       & RMSE & 1.7178 & 1.9494 & 2.4374 & 1.8117 & 1.6780 & 1.6633 & 1.6748 & 1.9180 & \textbf{1.5100} & 1.5220 & 10.1202 & 1.5251$\pm$0.0095 \\
\cmidrule(lr){3-15}
& \multirow{3}{*}{50\%} & MAE & 1.0106 & 0.8876 & 1.4058 & 1.0163 & 0.8328 & 0.9177 & 0.9175 & 1.6325 & 0.8080 & 0.7302 & 0.7540 & \textbf{0.5413$\pm$0.0016} \\
&                       & MSE & 2.9517 & 3.8012 & 6.7998 & 3.5384 & 2.8790 & 2.8296 & 2.8808 & 5.6453 & 2.9165 & \textbf{2.3816} & 38.4134 & 2.4641$\pm$0.0112 \\
&                       & RMSE & 1.7181 & 1.9497 & 2.6077 & 1.8811 & 1.6968 & 1.6821 & 1.6973 & 2.3760 & 1.7078 & \textbf{1.5433} & 6.1979 & 1.5698$\pm$0.0036 \\
\midrule

\multirow{12}{*}{\rotatebox{90}{IM-salt}}
& \multirow{3}{*}{3\%} & MAE & 1.4237 & 1.2216 & 1.8115 & 0.6131 & 0.6769 & 1.3986 & 1.5420 & 1.3941 & 0.7384 & 0.9373 & 0.7255 & \textbf{0.2413$\pm$0.0020} \\
&                       & MSE & 3.7172 & 5.4184 & 7.0451 & 1.8042 & 1.9648 & 3.6578 & 4.7615 & 4.6531 & 1.6872 & 2.9306 & 2.9685 & \textbf{0.4004$\pm$0.0068} \\
&                       & RMSE & 1.9280 & 2.3277 & 2.6543 & 1.3432 & 1.4017 & 1.9125 & 2.1821 & 2.1571 & 1.2989 & 1.7119 & 1.7229 & \textbf{0.6327$\pm$0.0054} \\
\cmidrule(lr){3-15}
& \multirow{3}{*}{10\%} & MAE & 1.4236 & 1.2271 & 1.8285 & 0.6722 & 0.7166 & 1.4050 & 1.5519 & 1.3322 & 0.8152 & 0.9668 & 0.7652 & \textbf{0.2442$\pm$0.0015} \\
&                       & MSE & 3.7178 & 5.4507 & 7.2231 & 2.0874 & 2.1118 & 3.6831 & 4.8541 & 3.9229 & 2.0113 & 3.0110 & 3.1567 & \textbf{0.4134$\pm$0.0062} \\
&                       & RMSE & 1.9282 & 2.3347 & 2.6876 & 1.4448 & 1.4532 & 1.9191 & 2.2032 & 1.9806 & 1.4182 & 1.7352 & 1.7767 & \textbf{0.6430$\pm$0.0048} \\
\cmidrule(lr){3-15}
& \multirow{3}{*}{30\%} & MAE & 1.4235 & 1.2270 & 1.8687 & 0.8305 & 0.8401 & 1.4130 & 1.5973 & 1.3788 & 1.0066 & 1.0069 & 0.8995 & \textbf{0.2623$\pm$0.0006} \\
&                       & MSE & 3.7186 & 5.4482 & 7.5827 & 2.8405 & 2.5486 & 3.6929 & 5.2078 & 3.7471 & 2.9830 & 2.9403 & 3.8095 & \textbf{0.4784$\pm$0.0036} \\
&                       & RMSE & 1.9284 & 2.3341 & 2.7537 & 1.6854 & 1.5964 & 1.9217 & 2.2821 & 1.9357 & 1.7271 & 1.7147 & 1.9518 & \textbf{0.6916$\pm$0.0026} \\
\cmidrule(lr){3-15}
& \multirow{3}{*}{50\%} & MAE & 1.4242 & 1.2291 & 1.9116 & 0.9866 & 0.9818 & 1.4184 & 1.6666 & 1.4797 & 1.1938 & 1.0971 & 1.0337 & \textbf{0.3066$\pm$0.0003} \\
&                       & MSE & 3.7219 & 5.4612 & 7.9433 & 3.6043 & 2.9992 & 3.7065 & 5.6747 & 4.1353 & 3.8398 & 3.0953 & 4.4582 & \textbf{0.6508$\pm$0.0021} \\
&                       & RMSE & 1.9292 & 2.3369 & 2.8184 & 1.8985 & 1.7318 & 1.9252 & 2.3822 & 2.0335 & 1.9595 & 1.7593 & 2.1114 & \textbf{0.8067$\pm$0.0013} \\
\midrule

\multirow{12}{*}{\rotatebox{90}{IM-mimic}}
& \multirow{3}{*}{3\%} & MAE & 2.2870 & 1.9186 & 2.2682 & 0.5447 & 0.6679 & 2.0367 & 2.3558 & 1.7028 & 0.8025 & 1.7713 & 0.8893 & \textbf{0.3366$\pm$0.0032} \\
&                       & MSE & 9.1803 & 13.5178 & 10.8446 & 1.9776 & 3.0398 & 7.7702 & 10.4888 & 6.2644 & 2.5634 & 9.0478 & 6.0640 & \textbf{1.7897$\pm$0.0442} \\
&                       & RMSE & 3.0299 & 3.6767 & 3.2931 & 1.4063 & 1.7435 & 2.7875 & 3.2386 & 2.5029 & 1.6011 & 3.0080 & 2.4625 & \textbf{1.3377$\pm$0.0165} \\
\cmidrule(lr){3-15}
& \multirow{3}{*}{10\%} & MAE & 2.2861 & 1.9329 & 2.2959 & 0.7025 & 0.7333 & 2.0552 & 2.3553 & 1.7115 & 0.9028 & 1.6179 & 0.9204 & \textbf{0.3691$\pm$0.0008} \\
&                       & MSE & 9.1784 & 13.6278 & 11.0672 & 3.0782 & 3.3487 & 7.8265 & 10.4758 & 6.2726 & 3.3371 & 7.9826 & 6.2156 & \textbf{2.0552$\pm$0.0233} \\
&                       & RMSE & 3.0296 & 3.6916 & 3.3267 & 1.7545 & 1.8299 & 2.7976 & 3.2366 & 2.5045 & 1.8268 & 2.8253 & 2.4931 & \textbf{1.4336$\pm$0.0081} \\
\cmidrule(lr){3-15}
& \multirow{3}{*}{30\%} & MAE & 2.2834 & 1.9264 & 2.4225 & 1.1170 & 0.9450 & 2.1225 & 2.3962 & 1.8137 & 1.2264 & 1.4563 & 1.0722 & \textbf{0.4744$\pm$0.0013} \\
&                       & MSE & 9.1590 & 13.5730 & 12.1794 & 5.9564 & 4.3123 & 8.0951 & 10.6728 & 6.7752 & 5.5871 & 6.8742 & 7.1990 & \textbf{2.9868$\pm$0.0215} \\
&                       & RMSE & 3.0264 & 3.6842 & 3.4899 & 2.4406 & 2.0766 & 2.8452 & 3.2669 & 2.6029 & 2.3637 & 2.6219 & 2.6831 & \textbf{1.7282$\pm$0.0062} \\
\cmidrule(lr){3-15}
& \multirow{3}{*}{50\%} & MAE & 2.2817 & 1.9186 & 2.5610 & 1.4752 & 1.2054 & 2.1835 & 2.4558 & 2.0471 & 1.5141 & 1.5804 & 1.2844 & \textbf{0.5824$\pm$0.0022} \\
&                       & MSE & 9.1372 & 13.4982 & 13.3925 & 8.3926 & 5.3641 & 8.3967 & 10.9715 & 7.9972 & 7.1496 & 7.8797 & 8.6323 & \textbf{3.9210$\pm$0.0150} \\
&                       & RMSE & 3.0228 & 3.6740 & 3.6596 & 2.8970 & 2.3160 & 2.8977 & 3.3123 & 2.8279 & 2.6739 & 2.8071 & 2.9381 & \textbf{1.9801$\pm$0.0038} \\
\bottomrule
\end{tabular}%
\begin{tablenotes}
\item[] \textsuperscript{a}\cite{vanbuuren2011mice};\ 
\textsuperscript{b}\cite{stekhoven2012missforest};\ 
\textsuperscript{c}\cite{pujianto2019k};
\textsuperscript{d}\cite{mazumder2010softimpute};\
\textsuperscript{e}\cite{yoon2018gain};\ 
\textsuperscript{f}\cite{kyono2021miracle};\ 
\textsuperscript{g}\cite{du2024remasker};\
\textsuperscript{h}\cite{zheng2022diffusion}.
\end{tablenotes}
\end{threeparttable}
\caption{Imputation results (MAE, MSE, RMSE) across four RDBs and four MCAR (missing completely at random) missing ratios. Lower is better; the best result per row is bolded.}
\label{tab:main_results}
\end{table*}

\subsection{Graph-based RDB Imputation Performance}

Table~\ref{tab:main_results} reports MAE, MSE, and RMSE (mean $\pm$ std over three random seeds) of \method across four RDBs and four missing ratios. \method consistently achieves the lowest MAE and RMSE in nearly every setting and is competitive on MSE, with its advantage over baselines widening as missingness increases, consistent with single-table methods losing cross-table signal while \method still draws on its relational neighborhood; notably, all results of our method are handled by training once for each dataset, whereas several baselines are tuned separately per ratio. No single baseline is consistently the runner-up, and structure-agnostic methods (Mean, Median) are weakest throughout. \method's improvement over baselines is smaller on IM-ratebeer than on the other datasets, and the diffusion-based method TabCSDI is also unstable there. We investigate this with a cross-table dependency analysis (Figure~\ref{fig:combined}), which supports our central hypothesis that relational imputers' advantage comes from exploiting cross-table structure; the table-wise breakdown is analyzed in Appendix~\ref{sec:appendix-Analysis}. As a further reference, we compare against unconditional relational generators (ClavaDDPM, GRDM) adapted for imputation in Appendix~\ref{sec:appendix-additional-experiment}.



\subsection{In-depth Analysis}

\paragraph{Hyperparameter Analysis.}

\begin{figure}[t]
    \centering
    \includegraphics[width=\columnwidth]{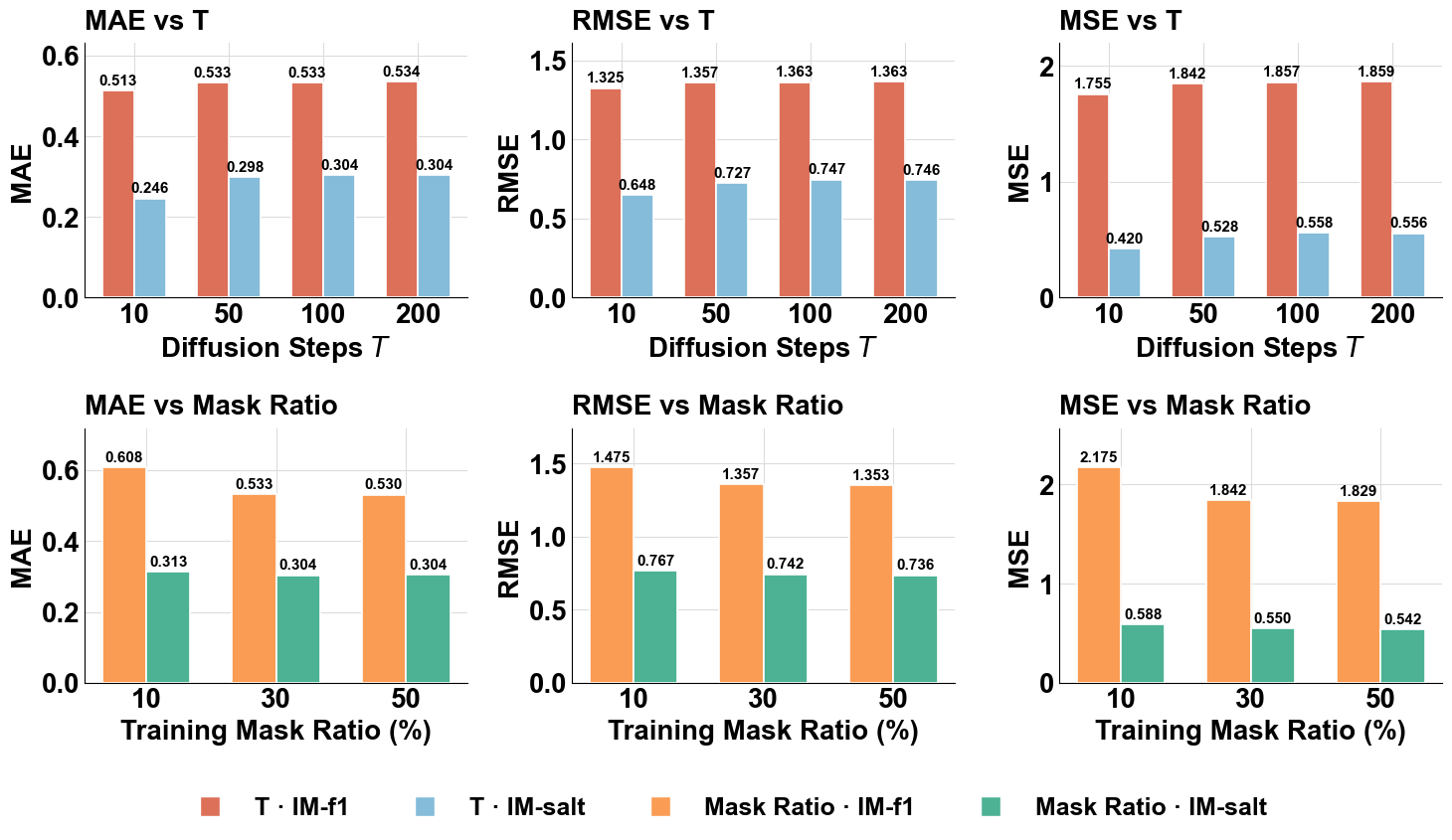}
    \caption{Sensitivity of \method to the number of diffusion steps $T$ and the training-time missing ratio on IM-f1 and IM-salt, evaluated under a 30\% test missing ratio.}
    \label{fig:para}
\end{figure}

 Figure~\ref{fig:para} shows \method's sensitivity to the diffusion steps $T$ and the training missing ratio, evaluated on IM-f1 and IM-salt, two datasets with markedly different schema sizes (9 vs. 4 tables) and scale (97K vs. 2.7M rows), under a 30\% test missing ratio. For the training missing ratio, 10\% underperforms 30\% and 50\% on both datasets, since too few target entries limit the cross-table signal. Error is lowest at $T=10$ and essentially flat through $T=100$ to $T=200$ on both datasets, indicating that far fewer steps than the hundreds to thousands typically required by standard DDPMs suffice for accurate imputation, benefiting sampling efficiency. We keep $T=50$ for the ablation and hop-setting studies and $T=10$ as the default in Table~\ref{tab:main_results} based on the hyperparameter analysis result.



\paragraph{Ablation Study.} 
Table~\ref{tab:ablation} ablates \method's three components on IM-f1 and IM-salt (30\% missing ratio). Removing diffusion noise (Relational Masked Autoencoder) causes by far the largest degradation (MAE +51\%/+34\%), showing stochastic corruption is far more effective than deterministic zero masking. Feature-level attention and MI regularizer give a consistent gain (1.3\%/4.1\% and 1.4\%/0.8\%), with their benefit varying by schema. Overall, observation-aware diffusion drives most of \method's improvement, with attention and MI acting as light auxiliary components.


\begin{table}[t]
\centering
\small
\setlength{\tabcolsep}{8pt}
\renewcommand{\arraystretch}{0.8}
\begin{tabular}{llccc}
\toprule
Dataset & Variant & MAE & MSE & RMSE \\
\midrule

\multirow{4}{*}{IM-f1}
& Full Model      & 0.5319 & 1.8439 & 1.3579 \\
& w/o Noise       & 0.8039 & 2.2597 & 1.5032 \\
& w/o Multi-Head  & 0.5390 & 1.8555 & 1.3622 \\
& w/o MI          & 0.5392 & 1.8866 & 1.3736 \\
\midrule

\multirow{4}{*}{IM-salt}
& Full Model      & 0.2985 & 0.5282 & 0.7268 \\
& w/o Noise       & 0.3989 & 0.7338 & 0.8566 \\
& w/o Multi-Head  & 0.3107 & 0.5616 & 0.7494 \\
& w/o MI          & 0.3010 & 0.5437 & 0.7373 \\
\bottomrule
\end{tabular}
\caption{Ablation of \method's three components on IM-f1 and IM-salt (30\% Missing ratio, T = 50). Each variant removes one component from the Full Model. Lower is better.}
\label{tab:ablation}
\end{table}

\begin{figure}[t]
    \centering
    \includegraphics[width=\linewidth]{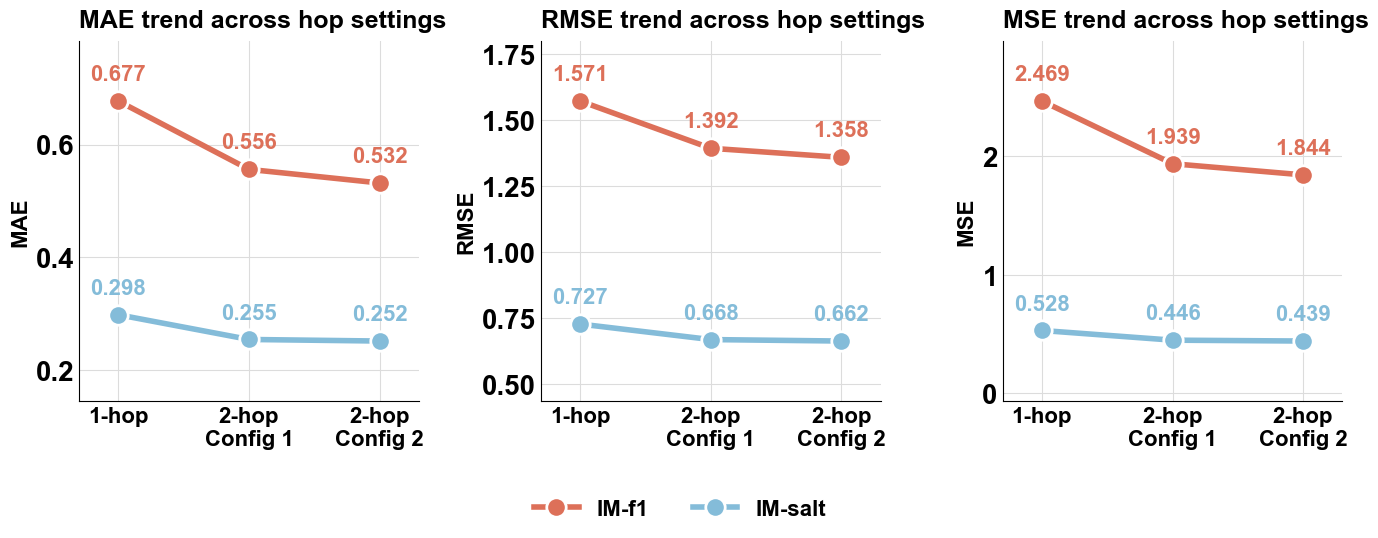}
    \caption{Metrics for \method on IM-f1 and IM-salt across neighbor depth sampling configurations. Lower is better.}
    \label{fig:hop}
\end{figure}

\begin{figure}[t]
\centering
\begin{subfigure}[b]{\linewidth}
    \centering
    \includegraphics[width=\linewidth]{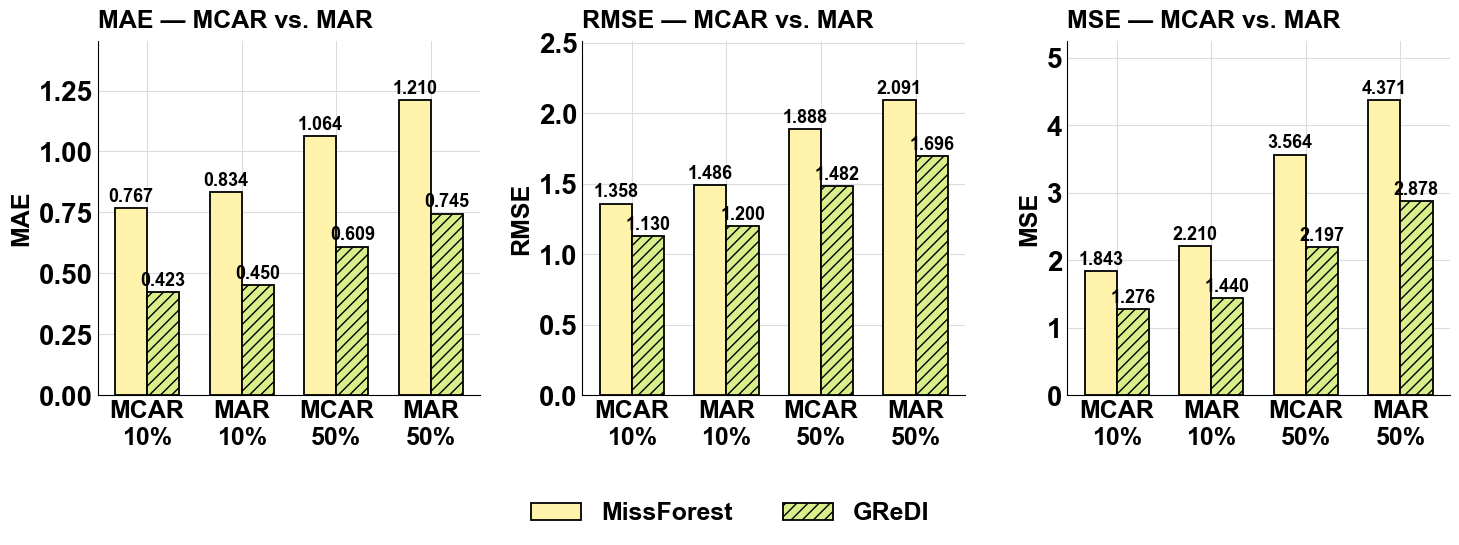}
\end{subfigure}

\begin{subfigure}[b]{\linewidth}
    \centering
    \includegraphics[width=\linewidth]{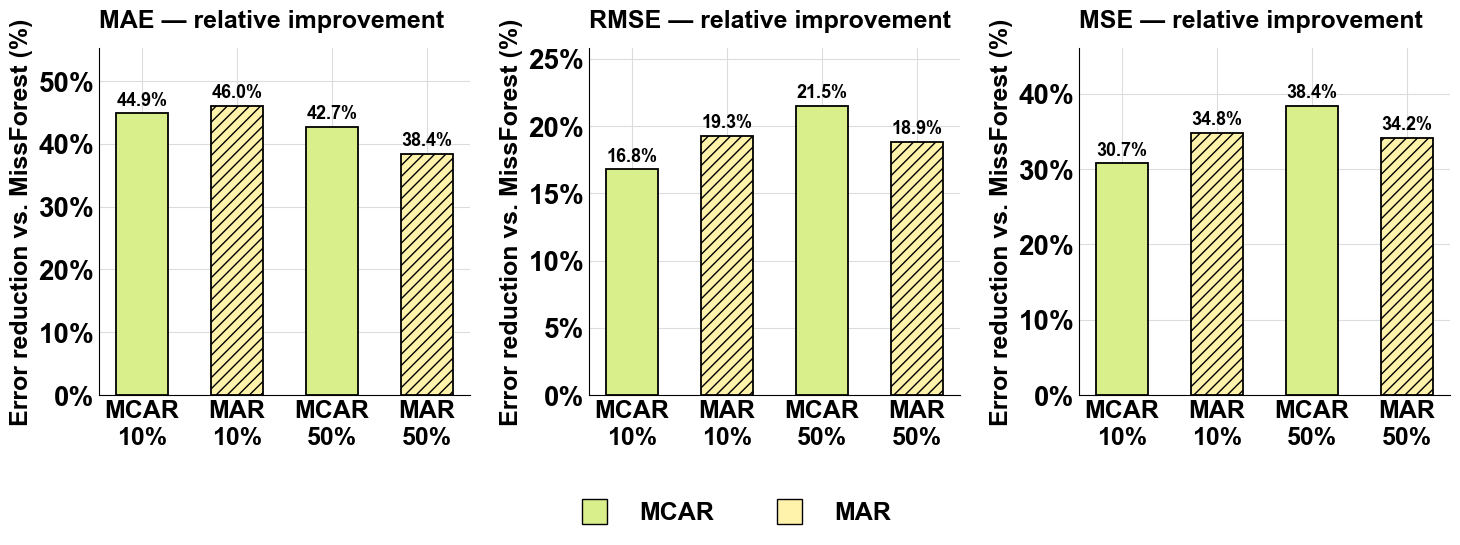}
\end{subfigure}
\caption{MissForest and \method under MCAR and MAR missing scenarios on IM-f1 at two ratios. Lower is better.}
\label{fig:mcar-mar}
\end{figure}

\paragraph{Neighborhood Depth Analysis.} 
Figure~\ref{fig:hop} shows 1-hop neighbors underperform both 2-hop configurations, and increasing the second-hop budget from 5 to 15 (Config~1 to Config~2) improves results further on both datasets at higher compute cost, as deeper hops reach further into the relational neighborhood. This supports the value of a larger receptive field: \method aggregates information from more PK--FK-connected rows, including other-table rows inaccessible to single-table imputers.


\paragraph{Missing Scenario Analysis.} 
Figure~\ref{fig:mcar-mar} compares \method against MissForest, the strongest single-table baseline on IM-f1, under MCAR (missing completely at random) and MAR (missing at random) (Appendix~\ref{sec:appendix-Missing}) at 10\% and 50\% masking. \method reduces MAE by 44.9\%/46.0\% (MCAR/MAR) at 10\% and 42.8\%/38.4\% at 50\%, outperforming MissForest on every metric and ratio. Since MAR ties missingness to each entity's relational identity, making it harder to impute, these gains show \method's benefit extends beyond MCAR.


\paragraph{Training and Sampling Efficiency.} All experiments were conducted with an NVIDIA L4 GPU (22.5 GB GPU memory) and 51 GB system RAM, with CUDA 12.8. Training \method for 50{,}000 steps with $T=10$, batch size = 256, and 2-hop $[-1, 15]$ neighbor sampling on IM-f1 takes approximately 4.3 hours (15{,}539.3 s), with peak GPU memory usage of 0.695 GB; sampling the IM-f1 test split takes approximately 54.6 seconds.






\section{Conclusion}
We proposed \method, to the best of our knowledge, the first generative and conditional heterogeneous graph learning framework for relational database
imputation. Specifically, \method built a conditional heterogeneous graph dif-
fusion-based relational database imputation method, and contained three core submodules, including dynamic observation-aware diffusion, intra-table attribute dependency modeling, and
distribution-imputation representation consistency, enabling effective imputation of missing values while preserving cross-table dependencies and complex relational structures. Extensive experiments across more than 700 evaluation cases under the proposed comprehensive evaluation scheme demonstrate the effectiveness of \method. We hope this work will provide a foundation for future research on relational database imputation and related relational learning tasks.
\method has two main limitations: it represents all attributes within a continuous diffusion space, which may limit fidelity for attributes with strong categorical or unstructured content; and it assumes the relational schema (PK-FK) is accurately provided. Future work includes relaxing this schema assumption, developing privacy-preserving relational database imputation methods, and extending \method to multi-modal relational databases by leveraging textual and visual information to improve imputation performance.

\section*{Acknowledgments}
This research was supported by the ARC Discovery Project (DP210100743).

\bibliography{reference}

\clearpage
\appendix
\section*{Appendix}
This is the appendix of our work: \textbf{`GReDI: Relational Database Imputation via Conditional Heterogeneous Graph Diffusion'}.
In this appendix, we present additional information regarding the relational database imputation problem and \method, including background preliminaries on relational databases, diffusion models, heterogeneous graph neural networks, and self-attention; an in-depth discussion situating \method relative to related work on tabular and diffusion-based imputation; dataset statistics, splitting, and preprocessing details; the training and sampling algorithms and implementation details; comprehensive baseline details and hyperparameters; and additional experimental results with detailed analysis.

\section{Background}
\label{sec:background}

\subsection{Relational Databases and Graph Representation}
\label{sec:bg-rdb}

A \emph{Relational Database} (RDB) $(\mathcal{R}, \mathcal{L})$ is defined by a set of $m$ interconnected tables, called relations, 
\begin{equation}
\mathcal{R} = \{R^{(1)}, \ldots, R^{(m)}\}.
\end{equation}
A database schema $\mathcal{L} \subseteq \mathcal{R} \times \mathcal{R}$ specifies the connections between them. A tuple $(R_{\text{child}}, R_{\text{parent}}) \in \mathcal{L}$ means that rows of $R_{\text{child}}$ reference rows of $R_{\text{parent}}$, forming a parent-child relationship. Each table $R^{(i)}$ represents one entity type and consists of $n_i$ rows $\{r_1^{(i)}, \ldots, r_{n_i}^{(i)}\}$. Every row $r$ has three components \cite{robinson2024relbench}: a primary key $p_r$, uniquely identifying $r$ within its table; a set of foreign keys $K_r \subseteq \{p_{r'} \mid r' \in R', (R,R') \in \mathcal{L}\}$, referencing $r$'s parent rows; and a set of attributes $\mathbf{x}_r$ describing this instance.

Primary and foreign keys encode structural information, while attributes encode row-level content. Separating the two, an RDB can be represented as an attributed, heterogeneous, directed graph \cite{robinson2024relbench}:
\begin{equation}
\mathcal{G} = (V, E, \mathcal{X}),
\end{equation}
 every row $r$ is mapped to a node $v = v(r) \in V$ of the type of its table; every primary-foreign key reference becomes a directed edge $(v_1, v_2) \in E$ with $p_{v_2} \in K_{v_1}$, typed by the pair of node types it connects; and $\mathcal{X} = \{\mathbf{x}_v \mid v \in V\}$, with $\mathbf{x}_v = \mathbf{x}_{r(v)} \in \mathbb{R}^{d_v}$, collects the non-key attributes of every row. This representation is faithful: the RDB can be reconstructed from $\mathcal{G}$ up to a permutation of the primary keys. We use $\mathcal{G}$ and $(\mathcal{R}, \mathcal{L})$ interchangeably below. Some tables, called \emph{dimension tables} \cite{robinson2024relbench}, store a small, largely static set of real-world entities (e.g., a table of countries). Because each row denotes a unique entity, dimension tables are commonly treated as fixed metadata rather than as data to be generated or imputed.

\subsection{Denoising Diffusion Probabilistic Models}
\label{sec:bg-ddpm}

Denoising Diffusion Probabilistic Models (DDPMs) \cite{sohl2015deep,ho2020ddpm} are latent-variable generative models that learn a data distribution $p(\mathbf{x}^{(0)})$ by reversing a fixed \emph{forward (diffusion) process} that gradually destroys structure in the data by adding Gaussian noise. Given a variance schedule $\beta_1, \ldots, \beta_T$, the forward process is a Markov chain
\begin{gather}
  q\big(\mathbf{x}^{(1:T)} \mid \mathbf{x}^{(0)}\big) = \prod_{t=1}^{T} q\big(\mathbf{x}^{(t)} \mid \mathbf{x}^{(t-1)}\big),
  \\ 
  q\big(\mathbf{x}^{(t)} \mid \mathbf{x}^{(t-1)}\big) = \mathcal{N}\big(\mathbf{x}^{(t)}; \sqrt{1-\beta_t}\,
  \mathbf{x}^{(t-1)}, \beta_t \mathbf{I}\big).
  \label{eq:bg-ddpm-forward}
\end{gather}
Writing $\alpha_t = 1-\beta_t$ and $\bar\alpha_t = \prod_{i=1}^{t}\alpha_i$, the Gaussian forward process has a closed form at any timestep $t$ without simulating the intermediate steps,
\begin{equation}
  q\big(x^{(t)} \mid x^{(0)}\big) = \mathcal{N}\big(x^{(t)}; \sqrt{\bar\alpha_t}\, x^{(0)},
  (1-\bar\alpha_t)\mathbf{I}\big),
  \label{eq:bg-ddpm-closedform}
\end{equation}
so a noisy sample at any $t$ can be drawn directly as $x^{(t)} = \sqrt{\bar\alpha_t}\, x^{(0)} + \sqrt{1-\bar\alpha_t}\, \varepsilon$, with $\boldsymbol{\varepsilon} \sim \mathcal{N}(0, \mathbf{I})$; this closed form is what makes training efficient. The \emph{reverse process} is another Markov chain with learned Gaussian transitions,
\begin{gather}
  p_\theta\big(x^{(0:T)}\big) = p\big(x^{(T)}\big) \prod_{t=1}^{T} p_\theta\big(x^{(t-1)}
  \mid x^{(t)}\big), 
  \\ 
  p_\theta\big(x^{(t-1)} \mid x^{(t)}\big) = \mathcal{N}\big(
  x^{(t-1)}; \boldsymbol{\mu}_\theta(x^{(t)}, t), \sigma_t^2\mathbf{I}\big),
  \label{eq:bg-ddpm-reverse}
\end{gather}
with $p(x^{(T)}) = \mathcal{N}(x^{(T)}; 0, \mathbf{I})$. 

The true posterior $q(x^{(t-1)} \mid x^{(t)}, x^{(0)})$ is itself Gaussian, with mean
\begin{equation}
  \boldsymbol{\tilde\mu}_t\big(x^{(t)}, x^{(0)}\big) = \frac{\sqrt{\bar\alpha}_{t-1}\,\beta_t}
  {1-\bar\alpha_t}\, x^{(0)} + \frac{\sqrt{\alpha_t}\,(1-\bar\alpha_{t-1})}{1-\bar\alpha_t}\,
  x^{(t)}.
  \label{eq:bg-ddpm-postmean}
\end{equation}
A network can therefore be trained to predict either the noise $\varepsilon$ that produced $x^{(t)}$ from $x^{(0)}$, or $x^{(0)}$ itself (the \emph{$x_0$-parametrization}); $\mu_\theta$ is then obtained by substituting the prediction into Eq.~\eqref{eq:bg-ddpm-postmean}. Training minimizes a variational upper bound on the negative log-likelihood,
\begin{equation}
  \mathcal{L}(\theta) = \mathbb{E}_q\!\left[-\log \frac{p_\theta(x^{(0:T)})}
  {q(x^{(1:T)} \mid x^{(0)})}\right] \geq \mathbb{E}_q\big[-\log p_\theta(x^{(0)})\big],
  \label{eq:bg-ddpm-elbo}
\end{equation}
which in practice is replaced by a simplified per-timestep mean-squared-error objective between the true and predicted quantity (noise or $x^{(0)}$) \cite{ho2020ddpm}. Sampling draws $x^{(T)} \sim \mathcal{N}(0,\mathbf{I})$ and applies Eq.~\eqref{eq:bg-ddpm-reverse} for $t = T, \ldots, 1$.

\subsection{Heterogeneous Graph Neural Networks}
\label{sec:bg-gnn}

Message-passing Graph Neural Networks (MP-GNNs) \cite{gilmer2017neural} learn node representations by iteratively aggregating information from a node's neighbors. Given initial node embeddings $\mathbf{h}_v^{0}$, one layer of message passing updates every node's embedding as
\begin{equation}
  \mathbf{h}_v^{l+1} = \mathrm{UPDATE}\Big(\mathbf{h}_v^{l},\; \mathrm{AGGR}\big(\{\mathbf{h}_u^{l} \mid u \in
  \mathcal{N}(v)\}\big)\Big),
  \label{eq:bg-gnn}
\end{equation}
where $\mathcal{N}(v)$ is the neighborhood of $v$ and $\mathrm{AGGR}$ is a permutation-invariant aggregator (e.g., sum or mean). In heterogeneous graphs with multiple node and edge types, the aggregation and update functions are made type-specific, so messages are transformed differently depending on the types of the sender and receiver \cite{schlichtkrull2018rgcn}. GraphSAGE \cite{hamilton2017graphsage} is a widely used instantiation that also supports fixed-size neighbor sampling, bounding
the memory and compute cost of a forward pass irrespective of a node's true degree, which matters for the large, high-degree graphs that RDBs produce. Stacking $K$ layers lets a node's final embedding $\mathbf{h}_v^{K}$ depend on all nodes within its $K$-hop neighborhood. Graph test-time adaptation studies how to adapt trained GNNs when graph structures shift between training and deployment~\cite{chen2026test}.

\subsection{Self-Attention}
\label{sec:bg-attn}

Self-attention \cite{vaswani2017attention} computes, for a sequence of $n$ token embeddings, a representation of each token as a weighted combination of all others. Given query, key, and value projections $Q, K, V \in \mathbb{R}^{n \times d_k}$ of the input tokens, single-head attention is
\begin{equation}
  \mathrm{Attn}(Q,K,V) = \mathrm{softmax}\!\left(\frac{QK^\top}{\sqrt{d_k}}\right) V,
  \label{eq:bg-attn}
\end{equation}
and multi-head self-attention (MAttn) runs $H$ independent copies of Eq.~\eqref{eq:bg-attn} on separate learned projections of the input and concatenates the results, so the model can jointly attend to different representation subspaces. A single linear projection of the whole token sequence cannot do this: self-attention lets every token's representation be updated based on its learned similarity to every other token, which makes it well suited to modeling dependencies within a fixed but unordered collection of tokens, such as the columns of a single table row.

\section{Related Work}
\label{sec:appendix-Relatedwork}
\paragraph{Missing Value Imputation in Tabular Data.}
Missing entries can reduce the evidence available for downstream tasks
such as clinical risk prediction, fraud detection, recommendation, and debias~\cite{yang2026mitigating}. Tabular imputation has long relied on classical statistical and iterative procedures, but recent work has shifted toward representation learning and generative approaches. One line learns latent representations directly from incomplete tables rather than relying on classical multiple imputation~\cite{vanbuuren2011mice,littlerubinStatisticalAnalysisMissing2002}: GRAPE formulates incomplete tables as bipartite sample-feature graphs~\cite{youHandlingMissingData2020}, extended to sensor streams~\cite{liMissingValueImputation2023} and weight-sharing autoencoders for attribute-missing graphs~\cite{tuWAGEWeightsharingAttributemissing2025}, while ReMasker re-masks observed entries during training for representations robust to the missingness pattern~\cite{du2024remasker}. A second line targets distributional modeling, via invertible transformations aligning incomplete batches in latent space~\cite{zhaoTransformedDistributionMatching2023} or modeling conditional uncertainty rather than a single point estimate~\cite{limImputeMissingEntries2026}. Mixed-type and text-rich tables have motivated LLM-enhanced imputation via high-order message passing~\cite{wangLLMenhancedMixedtypeData2025} or graph-augmented LLM prompt ensembles~\cite{heLLMForestEnsembleLearning2025}, though such methods remain prone to hallucination and can underperform MICE under certain missingness mechanisms~\cite{mangussiLLMMissingDataImputation2026}. Most of these methods operate at the level of a single table and do not capture relational dependencies across tables.

Our evaluation masks selected entries and uses the remaining values as conditioning evidence. In practice, some observed values may also be unreliable. In label distribution learning, prior work exploits correlations among labels~\cite{koumll}, recovers label distributions from biased annotations~\cite{koubldl}, and models annotation noise that varies across instances~\cite{koutnnls}. In federated multi-label learning, FedHarmony uses consensus label correlations to reconcile differences across clients~\cite{kou2026fedharmony}. An extension of \method could examine whether cross-table dependencies help identify unreliable observed values while
imputing missing entries.

\paragraph{Diffusion Models for Tabular Data.}
Diffusion models have become a strong paradigm for imputation following ~\cite{ho2020ddpm}, offering more stable optimization and multimodal generation than GAN- or VAE-based imputers. TabDDPM first showed diffusion can model heterogeneous columns in mixed-type tabular data~\cite{kotelnikovTabDDPMModellingTabular2022}, and TabCSDI extended this with conditional score-based diffusion and practical encodings for numerical and categorical variables~\cite{zheng2022diffusion}, both sampling from the conditional distribution of missing entries rather than direct reconstruction. A separate line trains diffusion directly on incomplete data: MissDiff masks the score-matching loss to avoid the biased objective of a separate imputation step~\cite{ouyangMissDiffTrainingDiffusion2023}, Diffputer couples diffusion with an EM-style procedure refining estimates while learning the joint distribution~\cite{zhangDiffputerEmdrivenDiffusion2025}, and RefiDiff combines predictive warm starts with diffusion-based refinement for local accuracy and global consistency~\cite{ahamedRefiDiffProgressiveRefinement2025}.

Other work targets conditioning quality, robustness, and inference speed: DiffImpute trains on complete data and refines inference via harmonization and accelerated sampling~\cite{wenDiffImpute2024}, and a unified transformer-based model with conditioning attention and dynamic masking handles both imputation and synthesis~\cite{villaizanValleladoDiffusionModelsTabular2024}. Closer to our setting, ClavaDDPM propagates dependency information across foreign-key-linked tables via cluster-guided diffusion~\cite{pang2024clavaddpm}, and GRDM~\cite{ketata2025grdm} jointly models all tables via graph-conditional diffusion without a fixed table order. None is directly applicable to original value recovery, since their objective spans the entire dataset rather than missing positions, and most require retraining per missing ratio. We address both gaps with a graph-conditioned diffusion model treating relational imputation as conditional completion rather than generation.

\begin{table}[t]
\centering
\small
{\renewcommand{\arraystretch}{0.85}
\setlength{\tabcolsep}{2pt}
\begin{tabular}{lll}
\toprule
Table & Masked column(s) & Conditioning column \\
\midrule
constructor\_results & points & constructors\_id \\
\midrule
constructor\_stands & points, position, wins & constructors\_id \\
\midrule
qualifying & number, position & drivers\_id \\
\midrule
races & year, round & circuits\_id \\
\midrule
results & \makecell[l]{number, grid,\\ positionOrder,\\points, laps, status} & drivers\_id \\
\midrule
standings & points, position, wins & drivers\_id \\
\bottomrule
\end{tabular}}
\caption{Conditioning columns for MAR masks on IM-f1, columns within a table share one conditioning column and
propensity set.}
\label{tab:f1-mar-rules}
\end{table}

\section{Experiment Details}
\label{sec:appendix-Experiment}
\subsection{Datasets}
\label{sec:appendix-cleaning}

\paragraph{Data Cleaning.}
We apply a uniform cleaning procedure to every table before further processing. First, columns with a missing rate above 40\% are dropped. Second, datetime-typed columns, together with string columns that can be heuristically parsed as timestamps, are dropped: \method does not model absolute timestamps and retains only structural and categorical features. Third, string columns that behave as free text or unique identifiers rather than modelable categories, and columns whose non-null values have an average length above 20 characters and a unique-value ratio above 0.5 are dropped. After column pruning, we drop any remaining rows with missing values row-wise.

\paragraph{Data Preprocessing.}
Categorical columns are label-encoded to integer codes prior to normalization. All columns are then normalized independently per column using a quantile transform (\texttt{QuantileTransformer}, output distribution set to normal) fit on the training split only, mapping each column's empirical distribution to a standard normal distribution; this matches the Gaussian forward and reverse diffusion process defined over approximately normally distributed inputs. Values falling outside the fitted quantile range at inference are clipped to $[-5, 5]$.

\subsection{Train/Test Splitting Strategy}
\label{sec:appendix-splitting}

We split each database by entity rather than by row, so that all records belonging to the same real-world entity (a customer, a patient, a race, and so on) fall entirely within either the training or the test partition, preventing information leakage through relational structure.

For each dataset, we designate one table as the \emph{central table} and use it as the split anchor:\texttt{admissions}, \texttt{customer}, \texttt{races}, and \texttt{states} for IM-mimic, IM-salt, IM-f1, and IM-ratebeer, respectively. The central table is split 80/20 with a fixed random seed (42) for reproducibility, and this partition is propagated to child tables transitively through foreign keys: a child row is assigned to the train or test partition according to whether the foreign key it carries falls in the train or test partition of the central table (or one of its descendants). 

Dimension tables, small reference tables shared across many rows of the fact tables (for example, item catalogs, category tables, or user tables), require special handling because they are often referenced by both training and test rows. For each dimension table, we check whether the set of entity IDs referenced by the training partition still overlaps with the set referenced by the test partition after the central-table split is propagated. If the two sets do not overlap, the dimension table is split accordingly; if they do overlap, which occurs when a dimension table is broadly shared across the whole database, the dimension table is instead duplicated in full into both partitions. This duplication is expected and intentional for dimension tables, and our leakage verification treats it as such rather than as an error, while continuing to check that fact-table primary keys never overlap between partitions.

\subsection{Relational Schema Construction}
\label{sec:appendix-schema}

Primary keys follow the naming convention \texttt{\{table\}\_id}, and a column named \texttt{\{other\_table\}\_id} is inferred as a foreign key referencing that table's primary key. We extend this rule to also match role-prefixed foreign keys, columns whose names ends in \texttt{\_\{table\}\_id} (such as \textsc{IM-salt}'s \texttt{soldto\_customer\_id}), so that multi-role foreign keys of the kind described in Section~\ref{sec:appendix-splitting} are correctly captured.

\subsection{Missing Value Mask}
\label{sec:appendix-Missing}
Our main experiments use missing completely at random (MCAR) masks: for each non-key column in a fact table, we independently select a uniformly random subset of entries to mask at each ratio (3\%, 10\%, 30\%, 50\%), so missingness is unrelated to any observed or unobserved variable.

For IM-f1, we additionally construct a MAR variant, where missingness depends on an observed conditioning column rather than occurring uniformly. Each table's masked columns share one conditioning column (Table~\ref{tab:f1-mar-rules}) and a fixed-seed, per-entity propensity drawn from an exponential distribution; rows are sampled for masking without replacement, weighted by this propensity, while the conditioning column itself is never masked. At a 30\% rate on \texttt{results.points}, this yields missing rates of 7.8\%, 27.2\%, and 55.5\% for low, medium, and high propensity drivers.

\begin{algorithm}[t]
\caption{\method Training}
\label{alg:training}
\begin{algorithmic}[1]
\REQUIRE Graph $\mathcal{G}=(V,E,\mathcal{X})$; ratio $\rho$; steps $T$; schedule
$\beta_{1:T}$; weights $\lambda_{\text{mse}}, \lambda_{\text{MI}}$
\ENSURE Denoiser weights $\theta$
\REPEAT
  \STATE $(\mathcal{V}_{v,K}, \mathcal{E}_{v,K}, \mathcal{X}_{v,K}^{(0)}) \sim$ disjoint $K$-hop neighbor sampling
  \STATE $t \sim \mathrm{Uniform}\{1,\ldots,T\}$
  \STATE $\mathbf{m}_v \sim \mathrm{Bernoulli}(\rho)^{d_v}$, \ $\boldsymbol{\varepsilon}_v \sim \mathcal{N}(0,\mathbf{I})$ for each $v$ in the sampled subgraph from a non-dimensional table
  \STATE $\tilde{\mathbf{x}}_v^{(t)} \leftarrow (\mathbf{1}-\mathbf{m}_v)\odot \mathbf{x}_v^{(0)} + \mathbf{m}_v \odot \big(\sqrt{\bar\alpha_t}\, \mathbf{x}_v^{(0)} + \sqrt{1-\bar\alpha_t}\, \boldsymbol{\varepsilon}_v\big)$ 
  \STATE $\mathbf{z}_v' \leftarrow \mathrm{sg}(\mathbf{h}_v')$ \COMMENT{clean view: $\mathbf{m} \leftarrow \mathbf{0}, t \leftarrow 0$, target nodes only}
  \STATE $\hat{\mathbf{x}}_v^{(0)}, \mathbf{z}_v \leftarrow f_\theta\big(\tilde{\mathcal{G}}_{v,K}^{(t)}, \mathcal{M}_{v,K}, t\big)$ 
  \COMMENT{missing view: target nodes only}
  \STATE $\mathcal{L}(\theta) \leftarrow \lambda_{\text{mse}}\, \mathcal{L}_{\text{mse}}(\theta) + \lambda_{\text{MI}}\, \mathcal{L}_{\text{MI}}(\theta)$
  \STATE $\theta \leftarrow \mathrm{AdamW}\big(\theta, \nabla_\theta \mathcal{L}(\theta)\big)$, update EMA
\UNTIL{converged}
\end{algorithmic}
\end{algorithm}

\begin{algorithm}[t]
\caption{\method Conditional Sampling (Imputation)}
\label{alg:sampling}
\begin{algorithmic}[1]
\REQUIRE Graph $(V,E)$, $\mathcal{X}^{\text{obs}}$, masks $\mathcal{M}$, denoiser $f_\theta$, steps $T$
\ENSURE $\{\mathbf{x}_v^{(0)}\}_{v \in V}$
\FOR{each $v \in V$}
  \STATE $\varepsilon_v \sim \mathcal{N}(0, \mathbf{I})$; \ $\mathbf{x}_v^{(T)} \leftarrow (\mathbf{1}-\mathbf{m}_v) \odot \mathbf{x}_v^{\text{obs}} + \mathbf{m}_v \odot \boldsymbol{\varepsilon}_v$
\ENDFOR
\FOR{$t = T, \ldots, 1$}
  \STATE Batch $K$-hop neighborhoods of all $v$ \COMMENT{shared $t$}
  \FOR{each $v \in V$ (in parallel)}
    \STATE $\hat{\mathbf{x}}_v^{(0)} \leftarrow f_\theta\big(\tilde{\mathcal{G}}_{v,K}^{(t)},
    \mathcal{M}_{v,K}, t\big)$ 
    \STATE $\mathbf{x}_v^{(t-1)} \leftarrow (\mathbf{1}-\mathbf{m}_v) \odot \mathbf{x}_v^{\text{obs}} +
    \mathbf{m}_v \odot \boldsymbol{\tilde\mu}_t\big(\mathbf{x}_v^{(t)}, \hat{\mathbf{x}}_v^{(0)}\big)$
  \ENDFOR
\ENDFOR
\RETURN $\{\mathbf{x}_v^{(0)}\}_{v \in V}$
\end{algorithmic}
\end{algorithm}

\begin{table*}[t]
\centering
\small
\begin{threeparttable}
{\renewcommand{\arraystretch}{0.6}
\setlength{\tabcolsep}{7pt}
\begin{tabular}{llcccc|llcccc}
\toprule
\multicolumn{6}{c}{IM-f1} & \multicolumn{6}{c}{IM-salt} \\
\cmidrule(lr){1-6} \cmidrule(lr){7-12}
Method & Ratio & MSE & MAE & RMSE & WD & Method & Ratio & MSE & MAE & RMSE & WD \\
\midrule
\multirow{4}{*}{\method}
 & 0.03 & 1.2435 & 0.4051 & 1.1151 & 0.0054
 & \multirow{4}{*}{\method} & 0.03 & 0.4068 & 0.2430 & 0.6378 & 0.0041 \\
 & 0.10 & 1.2765 & 0.4232 & 1.1298 & 0.0154
 & & 0.10 & 0.4205 & 0.2457 & 0.6484 & 0.0140 \\
 & 0.30 & 1.7610 & 0.5148 & 1.3270 & 0.0450
 & & 0.30 & 0.4816 & 0.2629 & 0.6939 & 0.0504 \\
 & 0.50 & 2.1675 & 0.6039 & 1.4722 & 0.1034
 & & 0.50 & 0.6522 & 0.3068 & 0.8076 & 0.1019 \\
\cmidrule(lr){1-6} \cmidrule(lr){7-12}
\multirow{4}{*}{GRDM\tnote{i}}
 & 0.03 & 7.7517 & 1.6662 & 2.7842 & \multirow{4}{*}{0.0363}
 & \multirow{4}{*}{GRDM\tnote{i}} & 0.03 & 6.9859 & 1.5528 & 2.6431 & \multirow{4}{*}{0.0356} \\
 & 0.10 & 7.8036 & 1.6707 & 2.7935 &
 & & 0.10 & 6.9743 & 1.5515 & 2.6409 & \\
 & 0.30 & 8.0178 & 1.6927 & 2.8316 &
 & & 0.30 & 7.0171 & 1.5586 & 2.6490 & \\
 & 0.50 & 8.0263 & 1.6942 & 2.8331 &
 & & 0.50 & 7.0194 & 1.5586 & 2.6494 & \\
\cmidrule(lr){1-6} \cmidrule(lr){7-12}
\multirow{4}{*}{ClavaDDPM\tnote{j}}
 & 0.03 & 8.2959 & 1.8130 & 2.8803 
 & \multirow{4}{*}{0.0548}
 & \multirow{4}{*}{ClavaDDPM\tnote{j}} & 0.03 & 7.4468 & 1.6398 & 2.7289 & \multirow{4}{*}{0.0201} \\
 & 0.10 & 9.2447 & 1.9552 & 3.0405 &
 & & 0.10 & 7.4102 & 1.6354 & 2.7222 & \\
 & 0.30 & 9.3486 & 1.9689 & 3.0575 & 
 & & 0.30 & 7.4228 & 1.6370 & 2.7245 & \\
 & 0.50 & 9.2083 & 1.9446 & 3.0345 & 
 & & 0.50 & 7.4222 & 1.6377 & 2.7244 & \\
\bottomrule                                                       
\end{tabular}}
\begin{tablenotes}                        
\footnotesize
\setlength{\leftmargin}{0pt}
\setlength{\labelwidth}{0pt}
\setlength{\labelsep}{0pt}
\setlength{\itemindent}{0pt}
\item[] \textsuperscript{i}\cite{ketata2025grdm};\ 
\textsuperscript{j}\cite{pang2024clavaddpm}
\end{tablenotes}
\caption{MSE, MAE, RMSE, and Wasserstein distance (WD) for \method, GRDM, and ClavaDDPM generation on rel-f1 and rel-salt. WD is constant across ratios for GRDM and ClavaDDPM since it does not depend on the number of masked cells. Results in this table are from a single run; see Table~\ref{tab:main_results} for mean±std across multiple seeds.}
\label{tab:grdm-clavaddpm}
\end{threeparttable}
\end{table*}

\begin{figure}[t]
    \centering
    \includegraphics[width=\columnwidth]{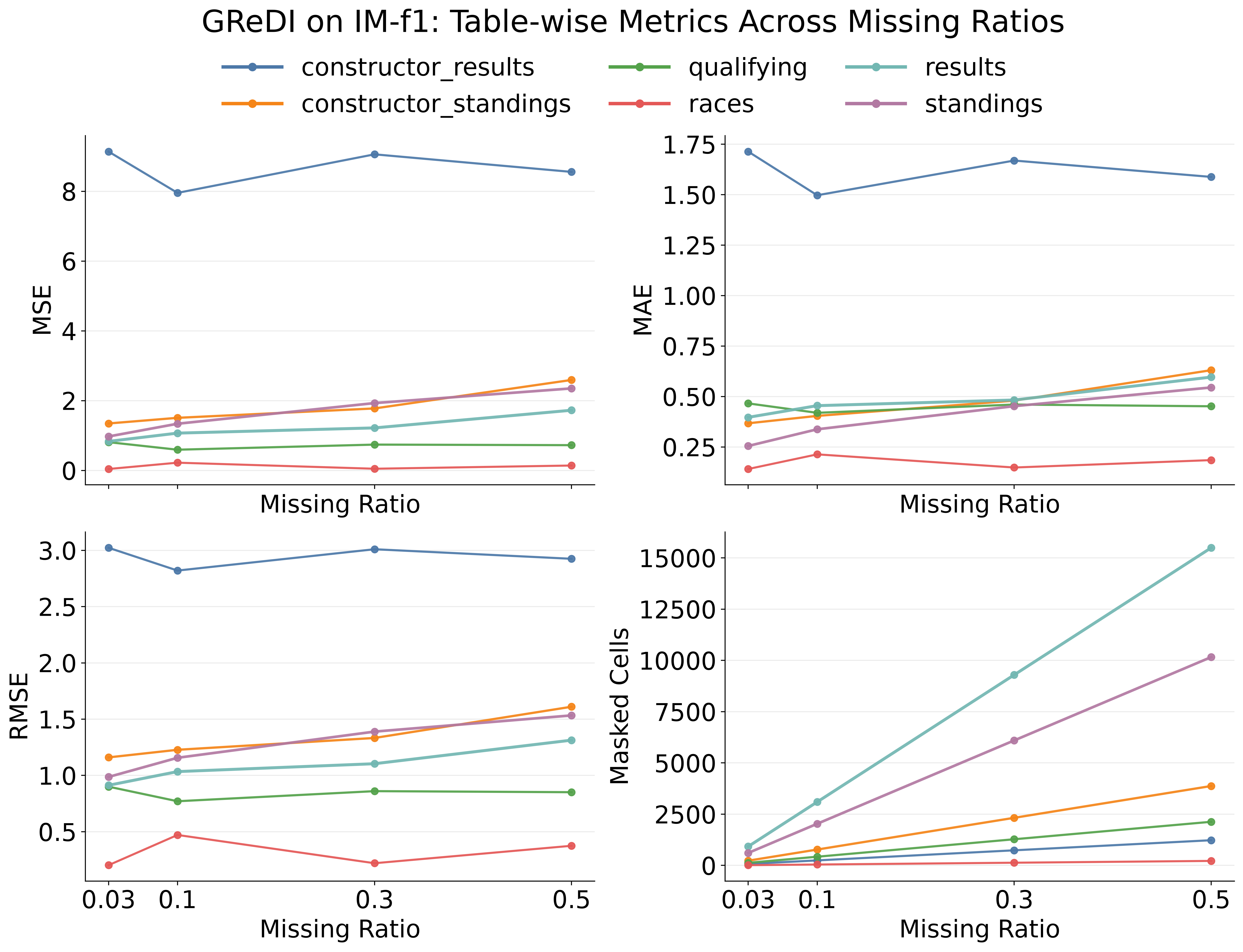}
    \caption{Per-table MSE, MAE, RMSE, and number of dynamic missing cells for \method on IM-f1.}
    \label{fig:f1-tablewise}
\end{figure}

\begin{figure}[t]
    \centering
    \includegraphics[width=\columnwidth]{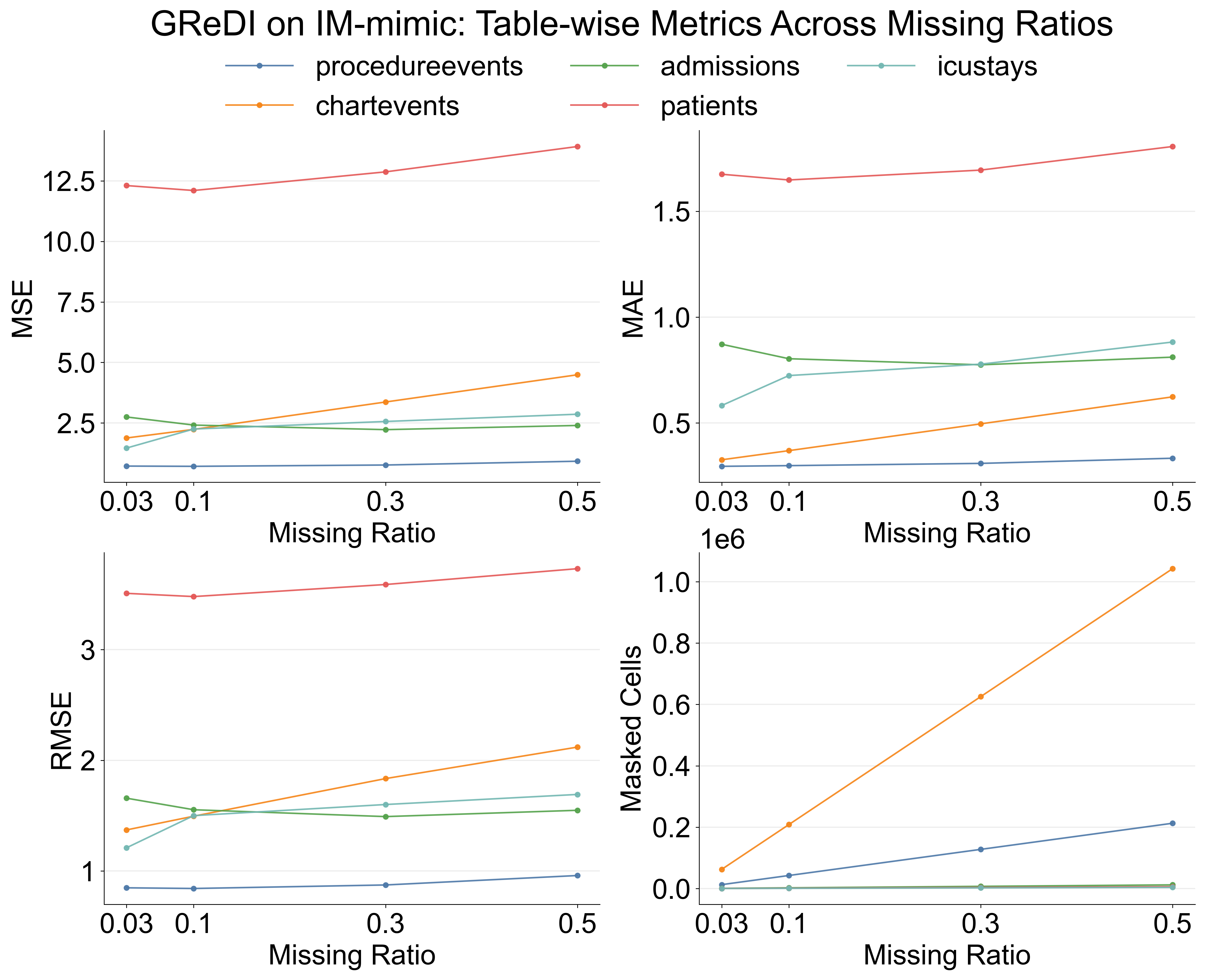}
    \caption{Per-table MSE, MAE, RMSE, and number of dynamic missing cells for \method on IM-mimic.}
    \label{fig:mimic-tablewise}
\end{figure}

\begin{figure}[t]
    \centering
    \includegraphics[width=\columnwidth]{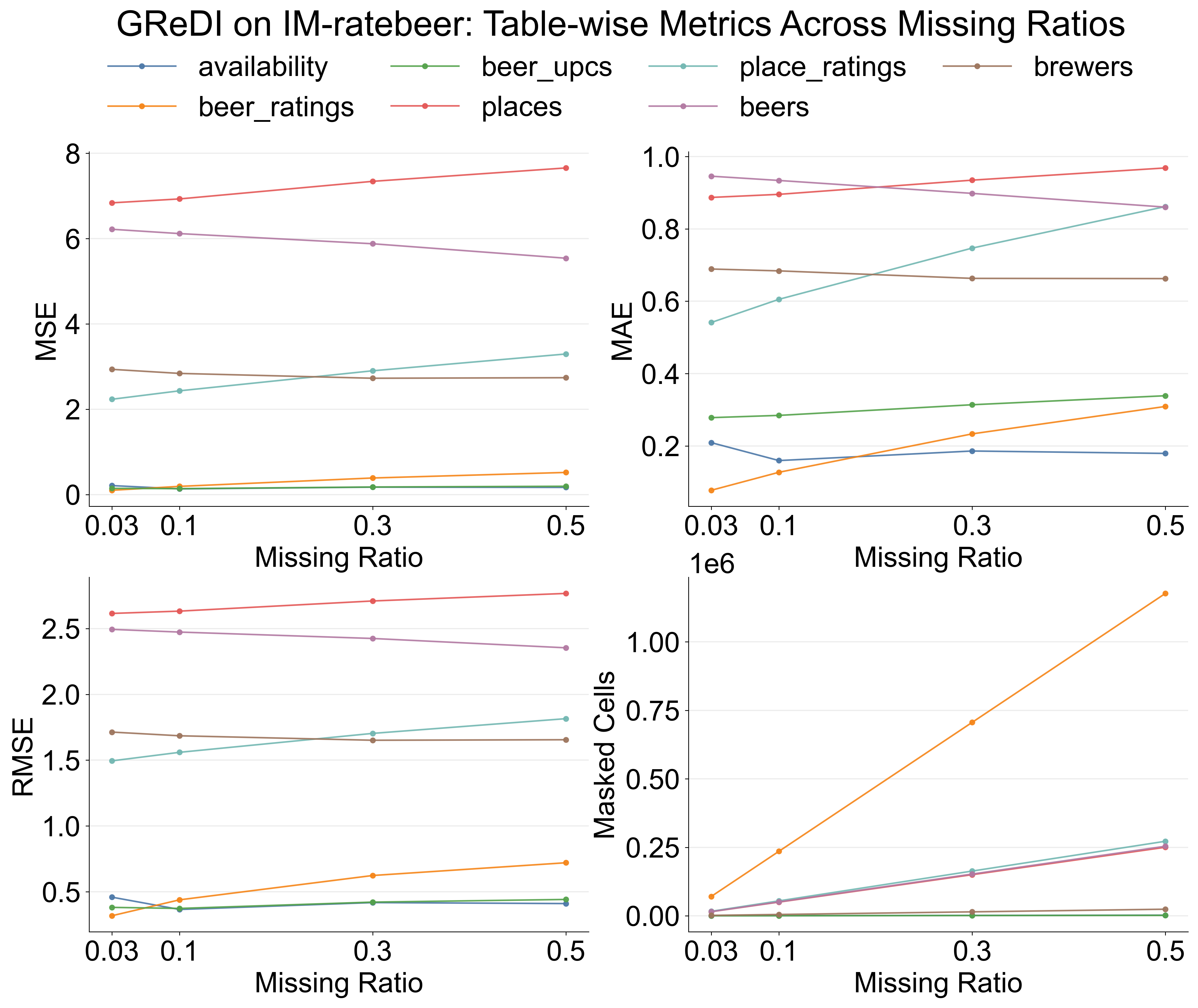}
    \caption{Per-table MSE, MAE, RMSE, and number of dynamic missing cells for \method on IM-ratebeer.}
    \label{fig:ratebeer-tablewise}
\end{figure}

\begin{figure}[t]
    \centering
    \includegraphics[width=\columnwidth]{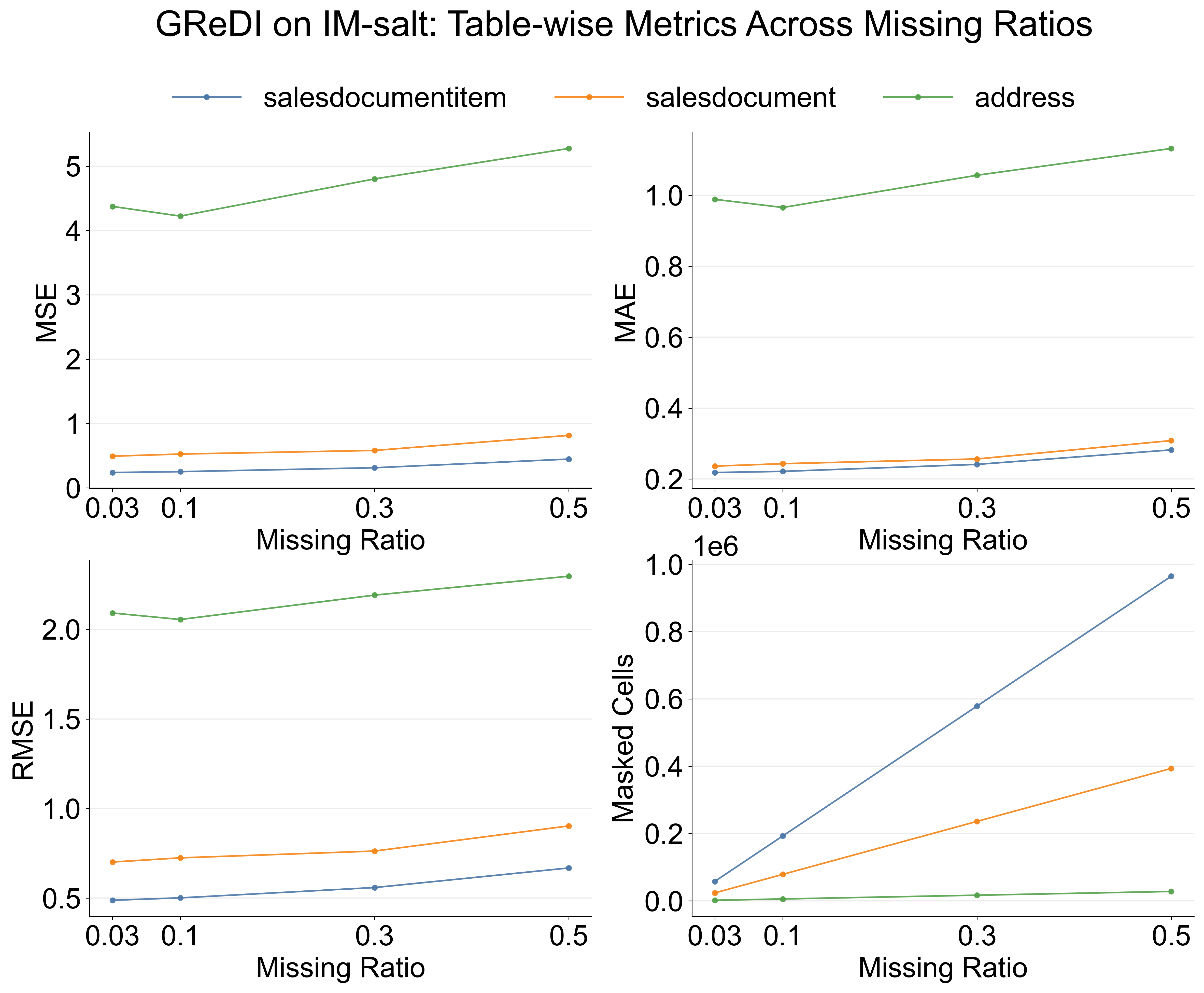}
    \caption{Per-table MSE, MAE, RMSE, and number of dynamic missing cells for \method on IM-salt.}
    \label{fig:salt-tablewise}
\end{figure}

\section{Training and Sampling}
\label{sec:Training-and-Sampling}

\subsection{Algorithms}
Algorithm~\ref{alg:training} and Algorithm~\ref{alg:sampling} summarize, in pseudocode, the training and conditional sampling procedures described in Section~3 of the main paper. Algorithm~\ref{alg:training} combines the dynamic observation forward corruption, the feature-tokenized and mask-conditioned denoising network, and the joint reconstruction and mutual-information training objective. Algorithm~\ref{alg:sampling} performs iterative reverse diffusion with value re-insertion at every step, so that observed entries are never altered, and only the missing entries are updated.

\subsection{Implementation Details}
\label{sec:appendix-Implementation}
The implementation is built on PyTorch 2.5.0, PyTorch Geometric 2.8.0, scikit-learn 1.6.1, NumPy 2.2.5, and Pandas 2.3.3. The relational graph construction and dataset handling follow the RelBench framework. \method is trained with $T=10$ diffusion steps for 50{,}000 training steps at a learning rate of 0.0008 and a training-time dynamic missing ratio of 0.3 with 256 hidden dimensions and 4 attention heads, shared across all four datasets. Batch size and neighbor sampling depth are dataset-specific: IM-f1 uses a batch size of 256 with 2-hop neighbor sampling ($[-1, 15]$, i.e., all first-hop neighbors and up to 15 second-hop neighbors per node); IM-salt uses a batch size of 2048 with the same $[-1, 15]$ 2-hop sampling; IM-ratebeer uses a batch size of 2048 with $[-1, 5]$ 2-hop sampling; and IM-mimic uses a batch size of 2048 with 1-hop sampling ($[-1]$, i.e., all first-hop neighbors).

\subsection{Hyperparameter Selection}
Batch size, learning rate, and the MI regularization weight were selected via manual search based on validation MAE and MSE. Batch size was searched over $\{256, 512, 2048, 4096\}$, yielding the dataset-specific values above. Learning rate was searched over $[0.0004, 0.0012]$, with a single value of 0.0008 selected and fixed across all datasets. The MI regularization weight was searched over $\{0, 0.1, 0.5, 1\}$, with 0.1 selected for all datasets.

\section{Baseline}
\label{sec:appendix-baselines}

\subsection{Baseline Details}
\begin{enumerate}
  \item \emph{Simple imputers} (Mean, Median) fill every missing entry with the corresponding column's mean or median computed from the observed training data.
  \item \emph{Classical single-table imputers}(MICE~\cite{vanbuuren2011mice}, MissForest~\cite{stekhoven2012missforest}, KNN~\cite{pujianto2019k}, SVD and SoftImpute~\cite{mazumder2010softimpute}) recover missing values via regression, random forests, nearest-neighbor lookup, and thresholded singular value decomposition, respectively.
  \item \emph{Deep single-table imputers}(GAIN~\cite{yoon2018gain}, MIRACLE~\cite{kyono2021miracle}, ReMasker~\cite{du2024remasker}) instead use adversarial, causally regularized, or masked autoencoding neural networks. All of the above treat every table independently and do not exploit PK-FK key relationships across the RDB.
  \item \emph{Diffusion-based relational database generators}, ClavaDDPM~\cite{pang2024clavaddpm} and GRDM ~\cite{ketata2025grdm}, trained using their official, unmodified procedures on the same training split as all other baselines. Neither can condition on observed entries to recover the original values. ClavaDDPM is compounded by the fact that rows are matched to real test entities only after sampling completes, so no observed value could be injected during the reverse process even in principle. We therefore fix the real PK-FK structure at inference and sample attributes via standard unconditional reverse diffusion. 
\end{enumerate}
For all trainable or fit-based baselines, model fitting uses only the training split, and the fitted model is then applied to the masked test split. All methods are trained and evaluated on the same normalized data. Normalization parameters are estimated from the training split and then applied to both train and test splits; metrics are computed on the normalized test missing entries. \method, TabCSDI, ClavaDDPM, and GRDM is trained once with a dynamic missing ratio and evaluated across all test missing ratios. For baselines whose training objective or implementation is tied to a fixed missing ratio/pattern, we follow the standard protocol and train separate models for each ratio.

\subsection{Baseline Hyperparameters and Implementation} 

All single-table baselines (MICE, SoftImpute, GAIN, and MIRACLE) use the default hyperparameters provided by the HyperImpute library \cite{jarrett2022hyperimpute}, which lets us compare methods on equal footing rather than tuning each one individually. Due to the runtime cost of these methods on our larger relational tables, we cap MIRACLE, whose causal-regularization step scales poorly with table size, at 200 optimization steps, and ReMasker, run with its official implementation, at 500 training epochs; all remaining hyperparameters follow each method's default configuration. KNN, MissForest, and SVD are implemented following their canonical algorithms \cite{pujianto2019k,stekhoven2012missforest,mazumder2010softimpute} using scikit-learn primitives, since scikit-learn's built-in KNNImputer does not scale to relational tables of our size and had to be reimplemented on top of lower-level nearest-neighbor primitives.

\begin{table*}[!t]
\centering
\small
\setlength{\tabcolsep}{2pt}
\renewcommand{\arraystretch}{0.8}
\begin{tabular}{llrrccccp{0.34\textwidth}}
\toprule
Dataset & Table & Train & Test & Dimension & Discrete & Continuous & Total & Masked Columns \\
\midrule

\multirow{9}{*}{rel-f1}
& circuits               & 74       & 74       & Yes & - & -  & -  & - \\
& constructors           & 211      & 211      & Yes & - & -  & -  & - \\
& drivers                & 857      & 857      & Yes & - & -  & -  & - \\
& races                  & 876      & 220      & No  & 0 & 2  & 2  & Cont: year, round \\
& qualifying             & 7,627    & 2,128    & No  & 0 & 2  & 2  & Cont: number, position \\
& results                & 20,849   & 5,165    & No  & 0 & 6  & 6  & Cont: number, grid, positionOrder, points, laps, status \\
& constructor\_results   & 9,801    & 2,459    & No  & 0 & 1  & 1  & Cont: points \\
& constructor\_standings & 10,439   & 2,582    & No  & 0 & 3  & 3  & Cont: points, position, wins \\
& standings              & 27,287   & 6,775    & No  & 0 & 3  & 3  & Cont: points, position, wins \\
\midrule

\multirow{6}{*}{rel-mimic}
& patients         & 16,000    & 4,000    & No  & 2 & 1  & 3  & Disc: gender, race; Cont: age \\
& admissions       & 16,000    & 4,000    & No  & 6 & 0  & 6  & Disc: admission\_type, admit\_providerid, admission\_location, insurance, language, marital\_status \\
& icustays         & 16,000    & 4,000    & No  & 1 & 1  & 2  & Disc: first\_careunit; Cont: los\_icu \\
& d\_items         & 4,095     & 4,095    & Yes & - & -  & -  & - \\
& procedureevents  & 142,680   & 35,480   & No  & 5 & 7  & 12 & Disc: caregiverid, valueuom, ordercategoryname, ordercategorydescription, statusdescription; Cont: value, orderid, patientweight, isopenbag, continueinnextdept, ORIGINALAMOUNT, ORIGINALRATE \\
& chartevents      & 2,088,810 & 521,274  & No  & 2 & 2  & 4  & Disc: caregiverid, valueuom; Cont: valuenum, warning \\
\midrule

\multirow{13}{*}{rel-ratebeer}
& place\_types    & 8         & 8         & Yes & - & -  & -  & - \\
& beer\_styles    & 105       & 105       & Yes & - & -  & -  & - \\
& countries       & 250       & 250       & Yes & - & -  & -  & -\\
& states          & 496       & 125       & No  & 0 & 0  & 0  & None \\
& availability    & 3,500     & 1,104     & No  & 1 & 3  & 4  & Disc: postal\_code; Cont: is\_in\_bottle, is\_on\_tap, is\_out \\
& brewers         & 10,980    & 3,203     & No  & 4 & 11 & 15 & Disc: name\_plain, city, zip\_code, phone; Cont: 11 columns \\
& beer\_upcs      & 11,032    & 3,024     & No  & 1 & 0  & 1  & Disc: upc \\
& favorites       & 11,871    & 3,036     & No  & 0 & 0  & 0  & None \\
& places          & 32,606    & 11,916    & No  & 7 & 35 & 42 & Disc: name\_plain, address, city, city\_plain, postal\_code, phone, comments; Cont: 35 columns \\
& beers           & 66,308    & 25,393    & No  & 2 & 18 & 20 & Disc: tags, admin\_note; Cont: 18 columns \\
& users           & 215,975   & 215,975   & Yes & - & -  & -  & - \\
& place\_ratings  & 219,704   & 77,749    & No  & 0 & 7  & 7  & Cont: ambiance, service, selection, food, value, overall, total\_score \\
& beer\_ratings   & 897,611   & 294,238   & No  & 1 & 7  & 8  & Disc: language; Cont: aroma, flavor, mouthfeel, appearance, overall, total\_score, description\_score \\
\midrule

\multirow{4}{*}{rel-salt}
& address           & 111,685   & 27,922   & No & 2 & 0 & 2  & Disc: COUNTRY, REGION \\
& customer          & 111,685   & 27,922   & No & 0 & 0 & 0  & None \\
& salesdocument     & 356,629   & 71,532   & No & 3 & 8 & 11 & Disc: SALESDOCUMENTTYPE, BILLINGCOMPANYCODE, TRANSACTIONCURRENCY; Cont: 8 columns \\
& salesdocumentitem & 1,688,891 & 321,486  & No & 1 & 5 & 6  & Disc: SALESDOCUMENTITEMCATEGORY; Cont: SALESDOCUMENTITEM, PLANT, SHIPPINGPOINT, PRODUCT, ITEMINCOTERMSCLASSIFICATION \\
\bottomrule
\end{tabular}
\caption{Summary of train/test split sizes and missing columns statistics for all tables. }
\label{tab:table_summary_all}
\end{table*}

\section{Additional Experiments}
\label{sec:appendix-additional-experiment}

\subsection{Reference Comparison with Unconditional Relational Generators}
Due to the computational cost of retraining ClavaDDPM and GRDM on large-scale relational graphs, we restrict this reference comparison to IM-f1 and IM-salt. Table~\ref{tab:grdm-clavaddpm} reports a reference comparison between \method and two unconditional relational generators, ClavaDDPM and GRDM, adapted for imputation. Since GRDM and ClavaDDPM are designed for unconditional database synthesis and cannot directly condition on the observed entries of a partially missing test database, this comparison should not be interpreted as a strictly matched model comparison. Instead, it illustrates the limitation of directly applying whole-database generators to conditional imputation. In contrast, \method explicitly keeps observed entries fixed and denoises only the missing entries. As expected, this conditional imputation formulation produces substantially lower reconstruction error than directly applying unconditional relational generators.

\subsection{Message Passing and Foreign-Key Features}
\label{sec:supp-relational-controls}

We measure the contribution of cross-table message passing on IM-f1 by removing the foreign-key edges used for message passing and retaining the same diffusion setup. Table~\ref{tab:supp-no-message-passing} shows that removing these edges raises MAE by 55.7--73.2\% and MSE by 74.5--104.7\% across the four missing ratios. At 30\% missingness, MAE increases from 0.5148 to 0.8106, and WD increases from 0.0450 to 0.1677.

\begin{table}[t]
\centering
\begin{tabular}{llrrrr}
\toprule
Ratio & Model & MAE & MSE & RMSE & WD \\
\midrule
3\%  & \method & \textbf{0.4051} & \textbf{1.2435} & \textbf{1.1151} & \textbf{0.0054} \\
      & w/o MP & 0.7016 & 2.5460 & 1.5956 & 0.0133 \\
\addlinespace
10\% & \method & \textbf{0.4232} & \textbf{1.2765} & \textbf{1.1298} & \textbf{0.0154} \\
      & w/o MP & 0.6819 & 2.3227 & 1.5241 & 0.0483 \\
\addlinespace
30\% & \method & \textbf{0.5148} & \textbf{1.7610} & \textbf{1.3270} & \textbf{0.0450} \\
      & w/o MP & 0.8106 & 3.0794 & 1.7548 & 0.1677 \\
\addlinespace
50\% & \method & \textbf{0.6039} & \textbf{2.1675} & \textbf{1.4722} & \textbf{0.1034} \\
      & w/o MP & 0.9405 & 3.7831 & 1.9450 & 0.3344 \\
\bottomrule
\end{tabular}
\caption{Message-passing ablation on IM-f1 under MCAR masking with different missing ratios. The w/o MP variant disables message passing by removing the foreign-key edges. WD denotes Wasserstein distance. Lower is better for all metrics.}
\label{tab:supp-no-message-passing}
\end{table}

We also compare per-table MissForest with MissForest applied to flattened features obtained through foreign-key joins. In Table~\ref{tab:supp-fk-join-missforest}, adding joined features reduces MissForest's MAE at every ratio. \method achieves a further 20--32\% reduction in MAE relative to join-based MissForest. Join-based MissForest has the lowest MSE at 3\% and 10\% missingness, and \method has the lowest MSE at 30\% and 50\%.

\begin{table}[t]
\centering
\begin{tabular}{lrrrrrr}
\toprule
Ratio
 & \multicolumn{2}{c}{per table}
 & \multicolumn{2}{c}{FK joins}
 & \multicolumn{2}{c}{\method} \\
\cmidrule(lr){2-3}\cmidrule(lr){4-5}\cmidrule(lr){6-7}
 & MAE & MSE & MAE & MSE & MAE & MSE \\
\midrule
3\%  & 0.768 & 1.884 & 0.508 & \textbf{1.062} & \textbf{0.405} & 1.244 \\
10\% & 0.765 & 1.844 & 0.553 & \textbf{1.258} & \textbf{0.423} & 1.276 \\
30\% & 0.916 & 2.696 & 0.705 & 2.033 & \textbf{0.515} & \textbf{1.761} \\
50\% & 1.067 & 3.570 & 0.884 & 2.961 & \textbf{0.604} & \textbf{2.167} \\
\bottomrule
\end{tabular}
\caption{Comparison with MissForest using features from foreign-key (FK) joins on IM-f1 under MCAR masking with different missing ratios. Lower is better. Bold indicates the lowest value for each metric and missing ratio.}
\label{tab:supp-fk-join-missforest}
\end{table}

On IM-f1 at 30\% MCAR missingness, GRAPE~\cite{youHandlingMissingData2020} and DiffPuter~\cite{zhangDiffputerEmdrivenDiffusion2025} obtain MAE/MSE values of 0.887/2.088 and 1.072/2.722, respectively, compared with 0.515/1.761 for \method.

\subsection{Categorical Attribute Imputation}
\label{sec:supp-categorical}

For \method, categorical attributes are label-encoded and then quantile-normalized as described in Section~\ref{sec:appendix-cleaning}. Table~\ref{tab:supp-categorical} reports accuracy on masked categorical entries in IM-salt. \method achieves the highest accuracy among the compared methods at all four missing ratios. At 50\% missingness, its accuracy is 0.827, compared with 0.637 for MissForest and 0.495 for mode imputation.

\begin{table}[t]
\centering
\begin{tabular}{lrrr}
\toprule
Missing ratio & Mode & MissForest & \method \\
\midrule
3\%  & 0.497 & 0.853 & \textbf{0.857} \\
10\% & 0.495 & 0.815 & \textbf{0.856} \\
30\% & 0.495 & 0.725 & \textbf{0.848} \\
50\% & 0.495 & 0.637 & \textbf{0.827} \\
\bottomrule
\end{tabular}
\caption{Accuracy on masked categorical entries in IM-salt. Higher is better.}
\label{tab:supp-categorical}
\end{table}

\subsection{Effect of the Reverse Sampling Procedure}
\label{sec:supp-sampling-controls}

We compare three inference procedures using the same trained model on IM-f1. The deterministic sampler iterates the reverse updates with $T=10$. The one-step sampler predicts $x_0$ directly from the initial noisy state. The stochastic sampler adds posterior noise and uses five chains. In Table~\ref{tab:supp-sampling}, deterministic iteration achieves the lowest MAE and WD at every missing ratio. Relative to one-step prediction, it reduces MAE by 16.6--23.5\% and WD by 38.6--58.7\%. Both alternatives achieve lower MSE and RMSE than deterministic iteration. We use deterministic iteration in the main evaluation to prioritize MAE and distributional fidelity as measured by WD.

\begin{table*}[t]
\centering
\begin{tabular}{llrrrr}
\toprule
Missing Ratio & Sampler & MAE & MSE & RMSE & WD \\
\midrule
3\%  & Iterative & \textbf{0.4051} & 1.2435 & 1.1151 & \textbf{0.0054} \\
      & One step & 0.4858 & \textbf{0.9616} & \textbf{0.9806} & 0.0088 \\
      & Posterior noise & 0.4457 & 1.0258 & 1.0128 & 0.0072 \\
\addlinespace
10\% & Iterative & \textbf{0.4232} & 1.2765 & 1.1298 & \textbf{0.0154} \\
      & One step & 0.5275 & \textbf{1.0554} & \textbf{1.0273} & 0.0313 \\
      & Posterior noise & 0.4871 & 1.1239 & 1.0601 & 0.0239 \\
\addlinespace
30\% & Iterative & \textbf{0.5148} & 1.7610 & 1.3270 & \textbf{0.0450} \\
      & One step & 0.6435 & \textbf{1.4265} & \textbf{1.1944} & 0.1090 \\
      & Posterior noise & 0.5863 & 1.5026 & 1.2258 & 0.0801 \\
\addlinespace
50\% & Iterative & \textbf{0.6039} & 2.1675 & 1.4722 & \textbf{0.1034} \\
      & One step & 0.7890 & 1.8581 & 1.3631 & 0.2226 \\
      & Posterior noise & 0.7054 & \textbf{1.8570} & \textbf{1.3627} & 0.1608 \\
\bottomrule
\end{tabular}
\caption{Reverse sampling comparison with the same trained model on IM-f1 under MCAR masking with different missing ratios. The deterministic iterative sampler uses $T=10$, and the posterior-noise sampler uses five chains. Lower is better for all metrics. Bold marks the best value for each metric and ratio.}
\label{tab:supp-sampling}
\end{table*}

\subsection{Concentrated Missingness}
\label{sec:supp-concentrated}

On IM-f1, \method obtains an MAE of 0.956 under 30\% row-wise masking and 0.607 when masking is restricted to the \texttt{results} table at a 50\% ratio. The corresponding per-table MissForest MAEs are 1.531 and 0.933.

\begin{table*}[t!]
\centering
\begin{tabular}{lrrrrrr}
\toprule
 & \multicolumn{3}{c}{Wasserstein distance}
 & \multicolumn{3}{c}{Cross-table Pearson correlation error} \\
\cmidrule(lr){2-4}\cmidrule(lr){5-7}
Missing ratio & \method & MissForest & Mean & \method & MissForest & Mean \\
\midrule
3\%  & \textbf{0.0054} & 0.0165 & 0.0448 & \textbf{0.0015} & 0.0041 & 0.0051 \\
10\% & \textbf{0.0154} & 0.0571 & 0.1546 & \textbf{0.0039} & 0.0125 & 0.0141 \\
30\% & \textbf{0.045}  & 0.198  & 0.465  & \textbf{0.0090} & 0.0318 & 0.0342 \\
50\% & \textbf{0.103}  & 0.400  & 0.769  & \textbf{0.0168} & 0.0539 & 0.0546 \\
\bottomrule
\end{tabular}
\caption{Distributional and cross-table fidelity of imputed IM-f1 tables under MCAR masking. Pearson correlation error measures disagreement with the ground-truth cross-table correlations. Lower is better.}
\label{tab:supp-distribution}
\end{table*}

\section{Additional Analysis}
\label{sec:appendix-Analysis}



\subsection{Table-Wise Analysis}
Figure~\ref{fig:f1-tablewise} breaks down \method's per-table MSE, MAE, RMSE, and number of missing cells on IM-f1 across all four missing ratios. Error does not scale simply with how many cells are missing: \texttt{constructor\_results} has the highest MSE, MAE, and RMSE of all six tables at every ratio despite having among the fewest masked cells, while \texttt{results} and \texttt{standings} accumulate far more masked cells as the missing ratio grows yet remain comparatively easy to impute, and \texttt{races} attains near-zero error throughout. This indicates that per-table error is driven mainly by each table's column types and value distributions rather than by the volume of missing entries. A similar pattern holds on the other three datasets. On IM-mimic (Figure~\ref{fig:mimic-tablewise}), \texttt{patients} has the highest MSE, MAE, and RMSE throughout despite its small size, while the far larger \texttt{chartevents} accumulates far more masked cells yet remains comparatively easy to impute. On IM-ratebeer (Figure~\ref{fig:ratebeer-tablewise}), \texttt{places} and \texttt{beers} consistently show the highest error despite modest table sizes, while the much larger \texttt{beer\_ratings} table stays comparatively low-error. The pattern is most pronounced on IM-salt (Figure~\ref{fig:salt-tablewise}): \texttt{address} has substantially higher error than the other two tables despite its small size, while the much larger \texttt{salesdocumentitem} table remains the easiest to impute.

Across all four datasets, the highest-error tables are consistently the smaller, entity-descriptive tables (\texttt{patients} on IM-mimic; \texttt{places} and \texttt{beers} on IM-ratebeer; \texttt{address} on IM-salt), while the largest, most populous tables (\texttt{chartevents}, \texttt{beer\_ratings}, \texttt{salesdocumentitem}) remain comparatively easy to impute even as they absorb far more masked cells at higher ratios. We attribute this to how much redundant relational signal each table provides: large record-type tables contain many structurally similar rows (repeated ratings, transaction line items, sensor readings) sharing predictable value patterns, giving \method abundant, mutually reinforcing context to condition on. Smaller entity-descriptive tables instead hold largely idiosyncratic, per-entity attributes (demographics, physical or address metadata) whose values correlate weakly with the linked rows in their neighborhood, leaving less relational signal to exploit regardless of how few cells are actually masked.

\subsection{Distributional and Cross-Table Fidelity}
\label{sec:supp-distribution}

We compare imputed and ground-truth tables on IM-f1 using per-column Wasserstein distance (WD) and the error in Pearson correlations for column pairs linked by foreign-key joins. As shown in Table~\ref{tab:supp-distribution}, \method yields lower WD and lower cross-table correlation error than both Mean and per-table MissForest at every missing ratio. At 30\% missingness, its WD is 0.045 versus 0.198 for MissForest, and its cross-table correlation error is 0.0090 versus 0.0318.

\end{document}